%% file: main.tex
\documentclass[10pt,twocolumn,letterpaper]{article}

\usepackage[pagenumbers]{cvpr} 

\input{preamble}
\definecolor{cvprblue}{rgb}{0.21,0.49,0.74}
\usepackage[pagebackref,breaklinks,colorlinks,allcolors=cvprblue]{hyperref}

\def\confName{CVPR}
\def\confYear{2027}

\title{MindPrism: Faithful fMRI-to-Image Reconstruction through Structured Conditioning and Initialization}

\author{Yoohwan Hwang \quad Sangmin Jo \quad Wootaek Jeong \quad Heung-Il Suk$^{*}$\\
Department of Artificial Intelligence, Korea University, Seoul, South Korea\\
{\tt\small \{yoohwan98, sangminjo, wtjeong, hisuk\}@korea.ac.kr}
}

\usepackage{capt-of}

\begin{document}

\twocolumn[{%
    \renewcommand\twocolumn[1][]{#1}%
    \maketitle

    \begin{minipage}{\textwidth}
        \centering
        \includegraphics[width=1.0\textwidth]{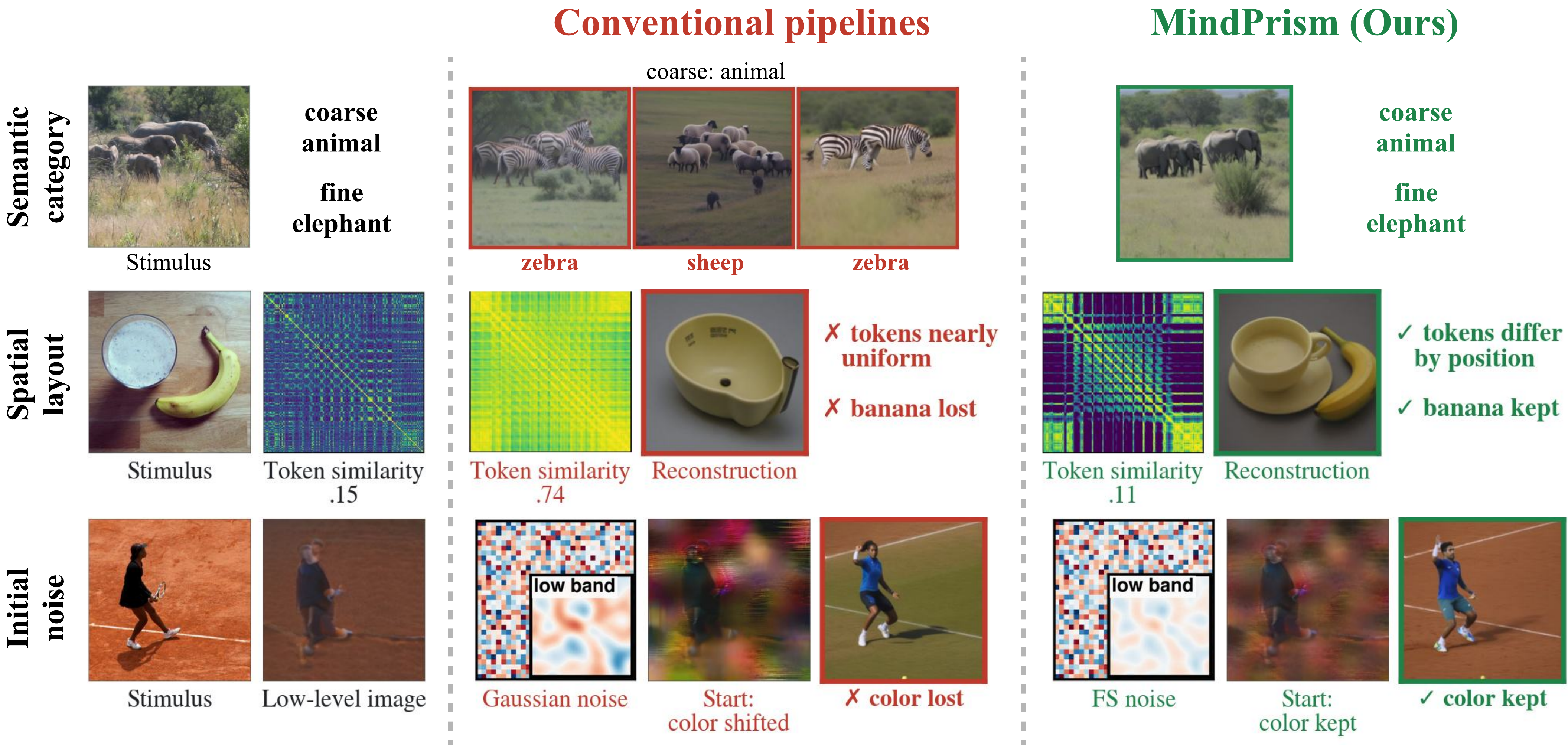}

        \captionof{figure}{
            \textbf{Conventional pipelines vs.\ MindPrism.} Top: conventional reconstructions reach the coarse category of the stimulus (animal) but hallucinate another fine category. Middle: condition-token similarity and reconstructions, highlighting position-specific tokens in MindPrism (numbers averaged over all test images). Bottom: starting noise, initial latents, and reconstructions with Gaussian or Frequency Split (FS) noise. FS removes low-frequency noise to preserve the decoded layout and color.
        }
        \label{fig:overview}
    \end{minipage}

    \vspace{1em}
}]

\begingroup
\renewcommand{\thefootnote}{\fnsymbol{footnote}}
\footnotetext[1]{Corresponding author.}
\endgroup

\input{sec/0_abstract}    
\input{sec/1_intro}
\input{sec/2_RelatedWork}

\input{sec/3_Method}
\input{sec/4_Experiments}
\input{sec/5_Conclusion}

\input{sec/6_LLM}

{
    \small
    \bibliographystyle{ieeenat_fullname}
    \bibliography{main}
}
\input{sec/X_suppl}
\end{document}

%% file: sec/0_abstract.tex
\begin{abstract}
While recent generative models have enabled highly realistic image reconstruction from functional magnetic resonance imaging (fMRI), these models frequently generate plausible hallucinations that miss the precise objects and regional content of the original stimulus. To bridge the gap between realism and faithful stimulus recovery, we propose \textbf{MindPrism}. Our framework addresses this challenge through two key innovations: \textbf{structured visual conditioning} and \textbf{frequency-aware generation}. First, MindPrism decomposes the semantic condition into overall scene semantics, decoded through readable and correctable coarse-to-fine categories, and spatially specific token residuals, capturing both what objects are present and where they are located. Second, we introduce Frequency Split Initialization, which selectively attenuates low-frequency noise applied to the decoded low-level latent. This preserves recovered composition and color cues without sacrificing the generative prior's ability to refine high-frequency details. Extensive experiments on the Natural Scenes Dataset demonstrate that MindPrism achieves state-of-the-art performance across all ten quantitative metrics. Furthermore, test-time interventions validate that our token residuals explicitly govern spatial object placement, confirming MindPrism's highly interpretable and structurally faithful decoding capabilities.

\end{abstract}

%% file: sec/1_intro.tex
\section{Introduction}
\label{sec:intro}

Decoding visual experience from brain activity has long been a central goal of visual neuroscience. Reconstructing images from functional magnetic resonance imaging (fMRI) makes the decoded information directly visible, in terms of recognizable objects, their appearance, and the composition of the scene. Advances in large-scale datasets that pair natural images with fMRI responses~\cite{allen2022massive} and pretrained image generative models~\cite{rombach2022high,xu2023versatile,ye2023ip,zhang2023adding} have enabled increasingly realistic reconstructions~\cite{chen2023seeing,takagi2023high,ozcelik2023natural,scotti2023reconstructing}. \textbf{Realism, however, is not the same as fidelity}. While current models synthesize visually plausible images, they frequently suffer from generative hallucinations, depicting a scene of the same general category rather than faithfully recovering the particular objects and precise spatial arrangements of the actually viewed stimulus.

To bridge this gap, recent methods typically employ a dual-branch architecture: a high-level branch and a low-level branch~\cite{ozcelik2023natural,scotti2024mindeye2,huo2024neuropictor,beliy2026brain}. The high-level branch maps fMRI responses to features extracted by pretrained image encoders such as CLIP, using their semantic representations to guide image generation. The low-level branch reconstructs a low-level image or its latent representation to provide appearance and layout cues. In pipelines initialized from the low-level image, noise is added to its latent representation, which is then refined under the predicted visual condition~\cite{ozcelik2023natural,beliy2026brain}, in the spirit of SDEdit~\cite{meng2022sdedit}. Stimulus fidelity therefore depends on how much stimulus-specific information each branch delivers to the generator.

Despite these advances, existing methods have two limitations. First, their \textbf{visual conditions are only weakly organized by semantic category or spatial position}. Although the low-level image provides an initial estimate of the stimulus, it cannot fully compensate for these gaps, as the visual condition continues to guide the content and spatial organization of the reconstruction throughout denoising. Our analysis reveals both types of gaps. The conditions predicted by previous methods usually reach the correct coarse category but often miss the fine category within it (Fig.~\ref{fig:overview}, top). Furthermore, the predicted condition tokens carry insufficient position-specific information. When each patch token is regressed separately~\cite{beliy2026brain}, the variation across tokens is only about a third as strong as in the stimulus. When the full token array is regressed~\cite{scotti2024mindeye2}, this variation has the right strength but agrees only weakly with that of the stimulus. Such conditions coincide with both semantic and structural errors, such as the omission of the banana and distortions in the spatial arrangement of objects (Fig.~\ref{fig:overview}, middle). Second, at inference, the \textbf{noise added to the initial latent disrupts the cues already recovered in the low-level image}. This noise is necessary to let the generator revise an imperfect estimate, but its low-frequency components act at the scale of scene layout and color, and they overwrite these cues before denoising begins (Fig.~\ref{fig:overview}, bottom).

To address these fundamental limitations, we propose \textbf{MindPrism}, a novel framework that strictly preserves stimulus fidelity by improving both the conditioning signal and the diffusion starting point. To construct a precise visual condition, MindPrism explicitly disentangles the prediction space. It infers overall scene semantics through a hierarchical coarse-to-fine categorical decoder, while a dedicated Spatial Estimator predicts token-specific residuals to capture how visual content varies across image regions. For the generation phase, we introduce Frequency Split Initialization. By removing the low-frequency band of the noise added to the decoded low-level latent, we safeguard the spatial layout and color composition, leaving only high-frequency noise to guide detail refinement.

In summary, our main contributions are:
\begin{itemize}
    \item We identify two critical information bottlenecks in current fMRI-to-image pipelines---spatial/semantic flattening due to fMRI signal noise and structural disruption from standard diffusion noise---and propose \textbf{MindPrism} to resolve both, achieving state-of-the-art reconstruction fidelity on the Natural Scenes Dataset.

    \item We introduce a \textbf{structured visual condition} that explicitly disentangles overall scene semantics from position-specific token residuals that dictate spatial object placement, supervising each separately; coarse-to-fine categories keep the semantics readable and correctable.

    \item We propose \textbf{Frequency Split Initialization}, a training-free technique that selectively attenuates low-frequency noise to preserve decoded low-level latent cues during conditional generation, and that also improves an existing pipeline without retraining.
\end{itemize}

%% file: sec/2_RelatedWork.tex
\section{Related Work}
\label{sec:related}

\paragraph{Visual conditions for fMRI-to-image reconstruction.}
Recent fMRI-to-image methods map neural responses into the representations of pretrained visual encoders and generative models~\cite{chen2023seeing,takagi2023high,scotti2023reconstructing}, and cross-subject models make this mapping more data-efficient~\cite{wang2024mindbridge,quan2024psychometry,scotti2024mindeye2,gong2025mindtuner,dai2025mindaligner}. Many pipelines further combine high-level semantic conditions with decoded low-level images~\cite{ozcelik2023natural,scotti2024mindeye2,beliy2026brain}, and others refine how the decoded features drive generation~\cite{huo2024neuropictor,zhang2026moving}. Image representations such as CLIP features describe both what an image contains and where it appears. Their semantics follow categories from broad to specific, which hierarchy-aware recognition exploits~\cite{bertinetto2020making,ge2023improving,kwon2024improving}, and their patch tokens retain localized content used for dense prediction~\cite{rao2022denseclip}. These reconstruction methods, however, leave this structure implicit and regress the target features as a single whole, either the full token array~\cite{scotti2024mindeye2} or each patch~\cite{beliy2026brain}. Because fMRI signals are noisy, such regression pulls uncertain components toward their mean, flattening the variation of content across positions. The resulting conditions convey what a scene is about, but less precisely which objects it contains and where they appear.

\paragraph{Noise design and frequency-aware generation.}
Image-guided diffusion balances preserving an input against modifying it with a generative prior~\cite{Choi2021ILVR}. A common approach perturbs the input and denoises it from an intermediate noise level~\cite{meng2022sdedit}, as do reconstruction pipelines that start from a decoded low-level image~\cite{ozcelik2023natural,beliy2026brain}. The frequency content of the noise also matters. Although all frequencies of white Gaussian noise carry comparable energy, its low-frequency components largely determine the global structure and color of the generated image~\cite{wu2024freeinit,lin2024common}, and replacing them with the low-frequency content of a color reference steers generation toward that reference without training~\cite{z2026colorful}. In reconstruction, this works against the input: a decoded low-level image is blurry and carries its information mainly in the low frequencies, which is exactly the band in which the added Gaussian noise injects random structure and color before denoising begins.

MindPrism addresses both points. Its condition combines overall scene semantics, decoded through coarse-to-fine category decisions, with explicitly supervised token residuals, so that it specifies both what the stimulus contains and where. Its Frequency Split Initialization removes, rather than replaces, the low-frequency band of the noise added to the decoded latent, keeping the decoded layout and color while the remaining noise still allows refinement.

%% file: sec/3_Method.tex
\section{Method}
\label{sec:method}
\subsection{Framework Overview}
\label{sec:decomp}
\begin{figure*}[t]
\centering\includegraphics[width=1.0\textwidth]{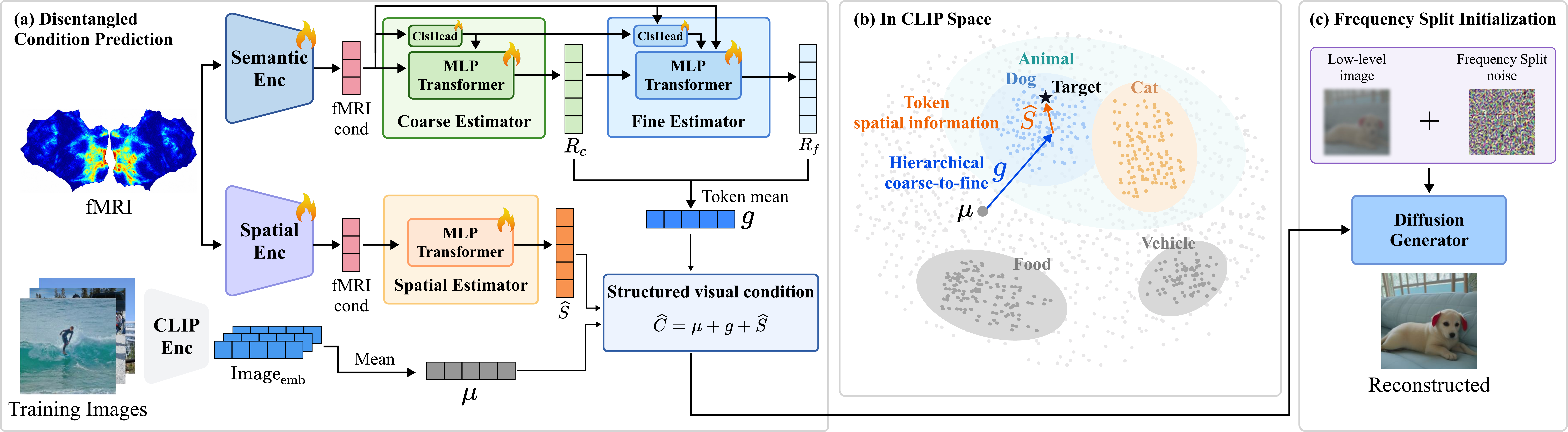}
\caption{ \textbf{MindPrism architecture.} (a) Category-guided coarse-to-fine prediction from the Semantic Encoder branch estimates the overall scene semantics, while the Spatial Estimator predicts token-specific residuals. Together with the fixed reference mean $\mu$, they form the structured visual condition $\widehat C$. (b) In CLIP space, $g$ carries the condition from the reference $\mu$ to the semantic cluster of the stimulus, and $\widehat S$ refines each token toward its specific target. (c) Frequency Split Initialization attenuates the low-frequency noise added to the low-level latent decoded from fMRI.}
\label{fig:architecture}
\end{figure*}

MindPrism reconstructs an observed stimulus from $x\in\mathbb{R}^{V_s}$, the normalized responses of $V_s$ fMRI voxels from subject $s$. As shown in Fig.~\ref{fig:architecture}, the Semantic Encoder branch uses (i) a Coarse Estimator and (ii) a Fine Estimator to predict the overall scene semantics $g$. The Spatial Encoder branch predicts token residuals $\widehat S$ that describe how visual content varies across positions. Together with a fixed reference $\mu$, these outputs jointly form the structured visual condition of the diffusion generator, which starts from the decoded low-level latent with Frequency Split noise.

\paragraph{Structured visual condition.} A frozen CLIP image encoder~\cite{radford2021learning, cherti2023reproducible} provides the supervision $C(I)\in\mathbb{R}^{N\times d}$ for an image $I$, where $N$ is the number of tokens and $d$ is their dimension. Let $\mu\in\mathbb{R}^{N\times d}$ be the mean feature of the training images. Using $\mu$ as a common visual reference, the model learns stimulus-specific deviations through the centered target $Z=C(I)-\mu$. Accordingly, the predicted condition is
\begin{equation}
    \widehat C_n=\mu_n+g+\widehat S_n,
    \label{eq:combine}
\end{equation}
where $n$ indexes token positions, $g\in\mathbb{R}^{d}$ is the overall scene semantics, and $\widehat S\in\mathbb{R}^{N\times d}$ has zero mean over tokens. This decomposition separates the content shared by all positions, which $g$ summarizes, from how content varies across positions, which $\widehat S$ describes, and allows each part to be supervised and analyzed separately.

\subsection{Semantic Encoder Branch}
\label{sec:ctof}
In the CLIP space, fine categories form clusters within their coarse category, and when a predicted condition misses the fine category, the error mostly remains within the correct coarse category (supplementary material). We therefore decode the overall scene semantics from coarse to fine categories. The Semantic Encoder maps $x$ to a hidden feature $h\in\mathbb{R}^{m}$ (fMRI cond in Fig.~\ref{fig:architecture}), where $m$ is the hidden dimension. The Coarse and Fine Estimators then predict visual token arrays $R_c,R_f\in\mathbb{R}^{N\times d}$, each with a token head consisting of MLP blocks followed by Transformer layers over the $N$ tokens.

\paragraph{Coarse Estimator.} From the feature $h$ of the Semantic Encoder, a classification head (ClsHead) predicts the coarse-category probabilities $p_c$ (12 COCO supercategories), and these probabilities guide the token head that produces $R_c$. Its target $T_c$ combines class prototypes, the averages of centered CLIP features of training images in each coarse category, according to the coarse labels $q_c$ of the stimulus. $R_c$ thus represents the visual content shared by the stimulus's coarse categories.

\paragraph{Fine Estimator.} The Fine Estimator receives the feature $h$ together with $p_c$ and $R_c$. With this coarse context, its classification head predicts the probabilities $p_f$ (80 fine COCO categories), which in turn guide the token head that produces $R_f$. Its target is the remainder $T_f=Z-T_c$, so $R_f$ represents the visual detail beyond the coarse content, guided by the fine categories. Because the coarse prediction is an input rather than an auxiliary output, coarse evidence propagates to the fine categories and to the overall semantics (Sec.~\ref{sec:ablation}).

\paragraph{Overall scene semantics.} The combined predictions provide the overall scene semantics $g=\text{AvgPool}(R_c+R_f)$. Both estimators are supervised with token-level targets, while only their combined token mean enters the final condition; the variation across tokens is left to the Spatial Estimator.

\paragraph{Training objective.} For a predicted token array $R$ and its target $T$, we use
\begin{equation}
    \ell_{\mathrm{vis}}(R,T)
    =
    \|R- T\|_2^2
    + \lambda_{\cos}\bigl[1-\cos(R,T)\bigr].
    \label{eq:align}
\end{equation}
Cosine similarity is computed over the flattened token arrays, and $\lambda_{\cos}$ weights direction alignment.
The estimators are trained jointly with the category losses,
\begin{align}
    \mathcal L_{\mathrm{cf}}
    ={}& \ell_{\mathrm{vis}}(R_c,T_c)
       + \ell_{\mathrm{vis}}(R_f,T_f)
       \nonumber\\
       &+ \operatorname{BCE}(p_c,q_c)
       + \operatorname{BCE}(p_f,q_f).
    \label{eq:ctof_loss}
\end{align}

\subsection{Spatial Encoder Branch}
\label{sec:spatial}
Images with similar overall semantics can differ in their accompanying objects, regional appearance, and configuration. Thus, the Spatial Encoder branch complements the overall scene semantics $g$ by predicting how visual content varies across token positions. We capture these stimulus-specific differences by
\begin{equation}
    S_n=Z_n-\text{AvgPool}(Z),
    \label{eq:spatial_target}
\end{equation}
where $Z=C(I)-\mu$ is the centered image representation defined above. Here, $S_n$ describes the visual information at position $n$ relative to the image's token mean.
The Spatial Encoder maps $x$ to a hidden feature $h_{\mathrm{sp}}$, and a token head produces $U\in\mathbb{R}^{N\times d}$, from which we remove the token mean,
\begin{equation}
    \widehat S_n=U_n-\operatorname{AvgPool}(U),
    \label{eq:spatial_prediction}
\end{equation}
so that $\widehat S$ changes the differences between positions without altering $g$. Under uncertainty, a squared-error objective tends to shrink such residuals toward zero, which flattens the differences between tokens. We therefore supervise their direction and magnitude separately:
\begin{equation}
    \mathcal L_{\mathrm{sp}}
    = 1-\cos(\widehat S,S)
      + \left[
          \log
          \frac{\max(\|\widehat S\|,\varepsilon)}
               {\max(\|S\|,\varepsilon)}
        \right]^2,
    \label{eq:spatial}
\end{equation}
computed over the full token arrays, where $\varepsilon>0$ stabilizes the ratio. The cosine term aligns the pattern of the residuals, and the log-norm term matches their strength. Trained with a squared error instead, the same estimator recovers the pattern equally well but only a third of the strength, and its reconstructions are significantly worse on five of the eight standard metrics (supplementary material).

\subsection{Frequency Split Initialization}
\label{sec:fs}
While the visual condition specifies content, the independently decoded low-level image provides composition and color cues, which the noise added during image-guided initialization can disrupt. Frequency Split Initialization acts as a high-pass filter on this noise.

Let $z_{\mathrm{low}}$ denote the VAE latent of the low-level image, which is decoded from fMRI by the low-level branch adopted from~\cite{beliy2026brain}, based on a deep image prior~\cite{lempitsky2018deep}. Given Gaussian noise $\epsilon\sim\mathcal N(0,I)$, Frequency Split Initialization constructs the starting latent as
\begin{equation}
    \epsilon_{\mathrm{FS}}
    = \epsilon-L_\tau(\epsilon),
    \qquad
    u=z_{\mathrm{low}}+\sigma\epsilon_{\mathrm{FS}},
    \label{eq:fs}
\end{equation}
where $L_\tau$ is a Gaussian low-pass filter with standard deviation $\tau$ over the latent spatial dimensions and $\sigma$ is the noise level of the starting step. We remove only the low-frequency component of the added noise, leaving the low-level latent intact and retaining high-frequency noise for detail refinement, while subsequent denoising can still modify coarse structure.

Starting from $u$, the unCLIP generator~\cite{ramesh2022hierarchical,scotti2024mindeye2,beliy2026brain}, fine-tuned to the fMRI-predicted conditions, denoises under $\widehat C$, followed by SDXL refinement of~\cite{beliy2026brain} (Sec.~\ref{sec:implementation}).

%% file: sec/4_Experiments.tex
\section{Experiments}
\label{sec:experiments}

\subsection{Dataset}
\label{sec:dataset}
We evaluate MindPrism on the Natural Scenes Dataset (NSD)~\cite{allen2022massive}, which contains repeated fMRI measurements from eight participants viewing natural images from COCO~\cite{lin2014microsoft}. Training uses data from eight subjects, and reconstruction is evaluated on subjects 1, 2, 5, and 7 using the 1,000 shared test images, whose responses are averaged over three presentations. Following~\cite{beliy2026brain}, the 1,329 image identities of the subject 1 validation set are excluded from supervised fitting. Unless otherwise stated, we report the mean performance over the four evaluated subjects. Data details are provided in the supplementary material.

\begin{figure*}[t]
\centering\includegraphics[width=\textwidth]{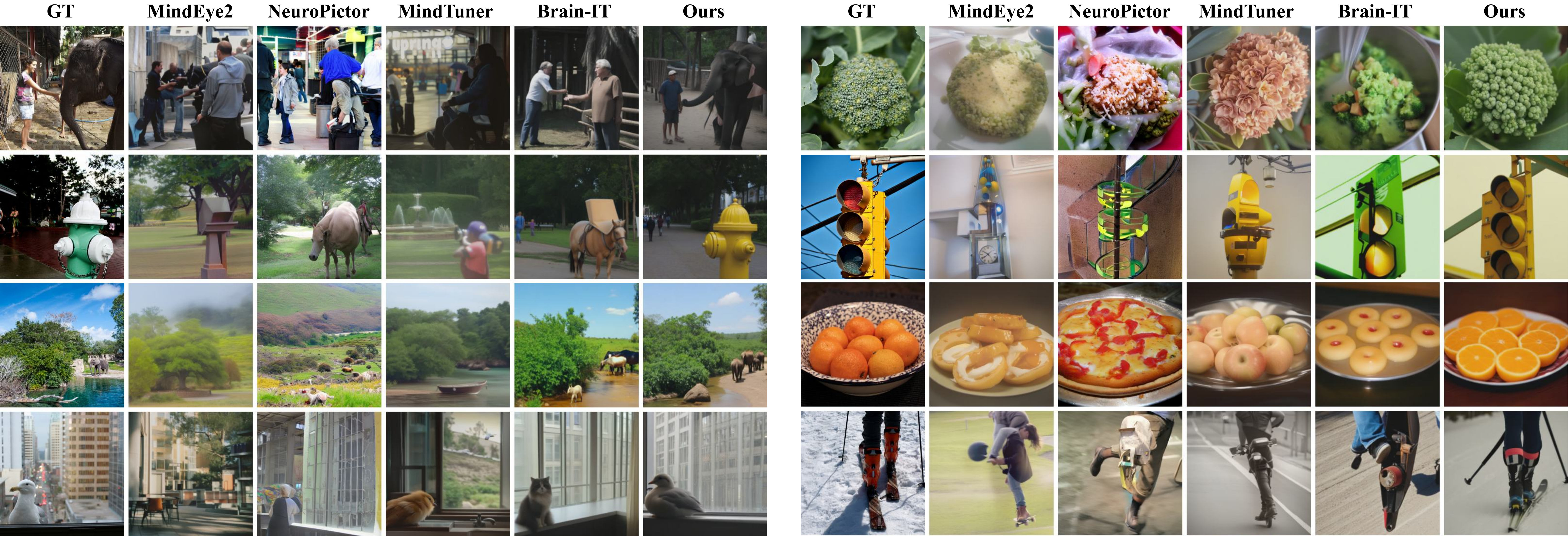}
\caption{\textbf{Qualitative reconstruction comparison.} Stimuli (GT) and reconstructions from MindEye2, NeuroPictor, MindTuner, Brain-IT, and MindPrism (Ours). The examples compare object identity, accompanying scene content, and composition.}
\label{fig:qualitative}
\end{figure*}

\subsection{Implementation Details}
\label{sec:implementation}
\paragraph{Architecture and training.}
The frozen OpenCLIP ViT-bigG/14 encoder provides $256\times1664$ features. The neural decoders use subject-specific input projections, four residual MLP blocks of width 2,048, and Transformer token heads. The coarse-to-fine decoder is trained first ($\lambda_{\cos}=0.1$), and its trunk initializes the Spatial Estimator. We aggregate predictions from five independently seeded Spatial Estimators to reduce prediction variability. This averaging is not the source of the gains: with a single estimator and a generator re-tuned to it, MindPrism still outperforms the compared methods on all ten metrics (supplementary material). With the decoders frozen, the denoising network is fine-tuned on the predicted conditions. Inference uses a 50-step Euler sampler~\cite{karras2022elucidating} started at step 14 as in~\cite{beliy2026brain}, classifier-free guidance of 5.0, and $\tau=2$ latent pixels for Frequency Split Initialization, chosen on the validation set. The generated $256\times256$ image undergoes this SDXL refinement to produce the final $224\times224$ reconstruction. We generate one output per stimulus without candidate selection or additional denoising steps. Optimization settings are given in the supplementary material.

\paragraph{Evaluation.} Following~\cite{scotti2024mindeye2,beliy2026brain}, we report eight standard metrics: PixCorr, SSIM, two-way identification with AlexNet layers 2 and 5, InceptionV3, and CLIP ViT-L/14, and correlation distances with EfficientNet-B1 and SwAV. We also report the cosine similarity of CLIP-L and DINOv2~\cite{oquab2023dinov2} features. All methods are evaluated with the same evaluator. To measure category content, linear readouts trained on ground-truth image embeddings predict the coarse and fine COCO categories from each method's predicted condition and from its reconstruction. Because these readouts operate in the CLIP space that also supervises our model, and our model is trained with category targets, we additionally use two evaluators outside this space: a Mask2Former panoptic segmenter~\cite{cheng2021mask2former} that detects COCO objects in the stimuli and reconstructions, and a vision-language model (Qwen3-VL-8B~\cite{bai2025qwen3vltechnicalreport}) that names the category of a reconstruction without seeing the stimulus, or chooses which of two reconstructions is closer to a given stimulus. For each test image, metrics are averaged over the four subjects. Differences are tested with a paired bootstrap over test images with Holm correction over the eight standard metrics ($p<.05$).

\subsection{Experimental Results}
\label{sec:results}

\begin{table*}[t]
\caption{\textbf{Reconstruction fidelity on NSD.} Mean over subjects 1, 2, 5, and 7 on 1,000 test images. Top: full training data (about 40 hours per subject). Bottom: one hour of data per evaluated subject; MindPrism and Brain-IT (official code) are trained from scratch on these data, whereas MindEye2 and MindTuner are pretrained on the full data of the other seven subjects, a less strict setting. Bold: best within each block. $^\dagger$ Our re-implementation (no public code). $^\ddagger$ Authors' released reconstructions, available for 982 of the test images.}
\centering\small\setlength{\tabcolsep}{7.0pt}
\begin{tabular}{lrrrrrrrrrr}
\toprule
Method & PixCorr$\uparrow$ & SSIM$\uparrow$ & Alex(2)$\uparrow$ & Alex(5)$\uparrow$ & Inc.$\uparrow$ & CLIP$\uparrow$ & Eff.$\downarrow$ & SwAV$\downarrow$ & CLIP-L$\uparrow$ & DINO$\uparrow$ \\
\midrule
MindEye2 & .329 & .463 & .965 & .986 & .952 & .923 & .624 & .356 & .698 & .359 \\
NeuroPictor$^\ddagger$ & .233 & .408 & .965 & .983 & .949 & .929 & .636 & .349 & .711 & .342 \\
MindTuner$^\dagger$ & .316 & .466 & .948 & .980 & .940 & .908 & .665 & .386 & .676 & .314 \\
Brain-IT & .377 & .496 & .988 & .995 & .975 & .963 & .564 & .322 & .734 & .449 \\
MindPrism (Ours) & \textbf{.400} & \textbf{.501} & \textbf{.990} & \textbf{.996} & \textbf{.979} & \textbf{.970} & \textbf{.543} & \textbf{.303} & \textbf{.743} & \textbf{.465} \\
\midrule
\multicolumn{11}{l}{One hour of data per evaluated subject}\\
MindEye2 & .200 & .450 & .848 & .899 & .814 & .788 & .811 & .476 & .615 & .148\\
MindTuner$^\dagger$ & .186 & .447 & .825 & .872 & .786 & .740 & .859 & .517 & .584 & .107\\
Brain-IT & .263 & .457 & \textbf{.959} & \textbf{.970} & .885 & .867 & .758 & .453 & .633 & .217\\
MindPrism (Ours) & \textbf{.285} & \textbf{.483} & .931 & .963 & \textbf{.897} & \textbf{.889} & \textbf{.729} & \textbf{.419} & \textbf{.651} & \textbf{.234}\\
\bottomrule
\end{tabular}
\label{tab:main}
\end{table*}

\begin{table*}[t]
\caption{\textbf{Stimulus-specific semantic content.} Category readouts from the predicted condition and from the reconstruction, object detection with Mask2Former, and judgments of a vision-language model (VLM). VLM accuracy: the category named from the reconstruction alone matches the stimulus. NeuroPictor provides no condition in the CLIP token space.}
\centering\small\setlength{\tabcolsep}{4.9pt}
\begin{tabular}{lrrrrrrrrr}
\toprule
& \multicolumn{3}{c}{Readout from condition} & \multicolumn{3}{c}{Readout from reconstruction} & \multicolumn{2}{c}{Object detection} & \multicolumn{1}{c}{VLM judge}\\
\cmidrule(lr){2-4}\cmidrule(lr){5-7}\cmidrule(lr){8-9}\cmidrule(lr){10-10}
Method & Coarse mAP & Fine mAP & Fine top-1 & Coarse mAP & Fine mAP & Fine top-1 & Recall & mAP & Accuracy \\
\midrule
MindEye2 & .775 & .523 & .627 & .737 & .450 & .589 & .586 & .346 & .656\\
NeuroPictor$^\ddagger$ & -- & -- & -- & .718 & .435 & .578 & .534 & .309 & .595\\
MindTuner$^\dagger$ & .773 & .500 & .609 & .710 & .412 & .546 & .521 & .288 & .555\\
Brain-IT & .814 & .588 & .631 & .787 & .551 & .655 & .654 & .423 & .722\\
MindPrism (Ours) & \textbf{.828} & \textbf{.611} & \textbf{.650} & \textbf{.804} & \textbf{.586} & \textbf{.668} & \textbf{.675} & \textbf{.465} & \textbf{.745}\\
\bottomrule
\end{tabular}
\label{tab:semantic}
\end{table*}

\paragraph{Reconstruction fidelity.}
MindPrism achieves the best score on all ten metrics (Table~\ref{tab:main}, top). Against the next best score, the differences are significant on seven of the eight standard metrics and on par for AlexNet(2), and the CLIP-L gain is significant in each of the four subjects. Improvements span low-level measures (PixCorr $+.023$, SSIM $+.005$) and semantic ones (CLIP-L $+.009$, 95\% bootstrap CI $[.007, .012]$; DINOv2 $+.016$). When each evaluated subject provides only one hour of data (Table~\ref{tab:main}, bottom), MindPrism is best on eight of ten metrics and its CLIP-L margin over the next best score doubles (.651 vs.\ .633). The two exceptions are the AlexNet metrics, which compare local edges and textures at their image positions. This detail is supplied by the token residual (without it, AlexNet(2) drops from .931 to .778), which is one vector per token position rather than one vector shared by all positions and thus harder to estimate from scarce data (supplementary material).

\paragraph{Stimulus-specific content.}
Table~\ref{tab:semantic} examines whether the reconstructions contain the right objects. MindPrism recovers category information best both in its condition and in its final images, with the largest margins at the fine level (fine mAP .611 vs.\ .588 in the condition and .586 vs.\ .551 in the reconstruction). Evaluators outside the CLIP space support this result: the object detector finds more of the stimulus objects in MindPrism reconstructions (recall .675 vs.\ .654, mAP .465 vs.\ .423; both differences significant), and the VLM names the stimulus category more often from the reconstruction alone (74.5\% vs.\ 72.2\%). Two measures without any category list agree: shown the stimulus and two reconstructions, the VLM judges the MindPrism reconstruction closer to the stimulus in 55.6--83.5\% of the comparisons with the other methods (all 95\% CIs above 50\%), and MindPrism also ranks first in similarity to the human captions of the stimuli. More of the stimulus objects are also detected near their true position (47.2\% vs.\ 44.6\% for the strongest baseline; supplementary material).

\paragraph{Qualitative comparison.}
In Fig.~\ref{fig:qualitative}, MindPrism recovers the specific objects of the stimulus where the other methods often hallucinate a plausible but different one: the elephant beside the person, the fire hydrant, and the bird at the window become people, a horse, and a cat in other reconstructions.

\subsection{Analysis}
\label{sec:ablation}

\paragraph{Which component yields which gain.} Table~\ref{tab:ablation} removes the Spatial Estimator, Frequency Split Initialization (FS), or both, and also applies our FS to Brain-IT without retraining. The two parts of MindPrism act on different measures. FS raises low-level fidelity in either pipeline (PixCorr $+.025$ in MindPrism and $+.027$ in Brain-IT with the same noise seed), while the semantic metrics change by at most .003. The structured visual condition improves content: even without the Spatial Estimator and FS (w/o both), the Semantic Encoder branch alone exceeds Brain-IT in CLIP-L (.742 vs.\ .734) and fine-category mAP (.580 vs.\ .551), and with FS in both pipelines MindPrism is higher than Brain-IT + FS on eight of the ten metrics and in category content (fine-category mAP .586 vs.\ .546, object detection mAP $+.040$; 95\% CIs exclude zero). The two exceptions, PixCorr and SSIM, reward staying close to the start: the blurry low-level image alone scores .435 and .519, above every final reconstruction, and Brain-IT + FS departs from it less (pixel correlation with the low-level image .707 vs.\ .668). The Spatial Estimator, in contrast, improves PixCorr with the stimulus (.388 to .400) while the pixel correlation with the low-level image is unchanged (.668), i.e., it supplies layout of the stimulus that the low-level image lacks; it also raises fine-category mAP (.571 to .586), DINOv2, and SwAV. Only SSIM is slightly higher without it, as those reconstructions are structurally closer to the smooth low-level image (SSIM to it .513 vs.\ .503). Among the MindPrism variants, the full model achieves the highest PixCorr and fine-category accuracy. Details are in the supplementary material.

\begin{table}[t]
\caption{\textbf{Component ablation and Frequency Split (FS) in another pipeline.} Fine-category readouts are computed from the reconstructions. Variants without the Spatial Estimator use a generator adapted to their own condition. Top: Brain-IT without and with our FS, for reference. Bold: best MindPrism variant.}
\centering\small\setlength{\tabcolsep}{1.3pt}
\begin{tabular}{lccccccc}
\toprule
& \multicolumn{2}{c}{Low-level} & \multicolumn{3}{c}{Semantic} & \multicolumn{2}{c}{Fine cat.}\\
\cmidrule(lr){2-3}\cmidrule(lr){4-6}\cmidrule(lr){7-8}
Variant & PixCorr & SSIM & CLIP-L & DINO & SwAV$\downarrow$ & mAP & top-1\\
\midrule
Brain-IT & .377 & .496 & .734 & .449 & .322 & .551 & .655\\
Brain-IT + FS & .406 & .505 & .734 & .450 & .318 & .546 & .660\\
\midrule
Full & \textbf{.400} & .501 & .743 & .465 & \textbf{.303} & \textbf{.586} & \textbf{.668}\\
w/o spatial & .388 & \textbf{.505} & .740 & .453 & .315 & .571 & .655\\
w/o FS & .375 & .493 & \textbf{.745} & \textbf{.466} & .305 & \textbf{.586} & .662\\
w/o both & .358 & .494 & .742 & .451 & .317 & .580 & .659\\
\bottomrule
\end{tabular}
\label{tab:ablation}
\end{table}

\begin{figure*}[t]
\centering\includegraphics[width=\textwidth]{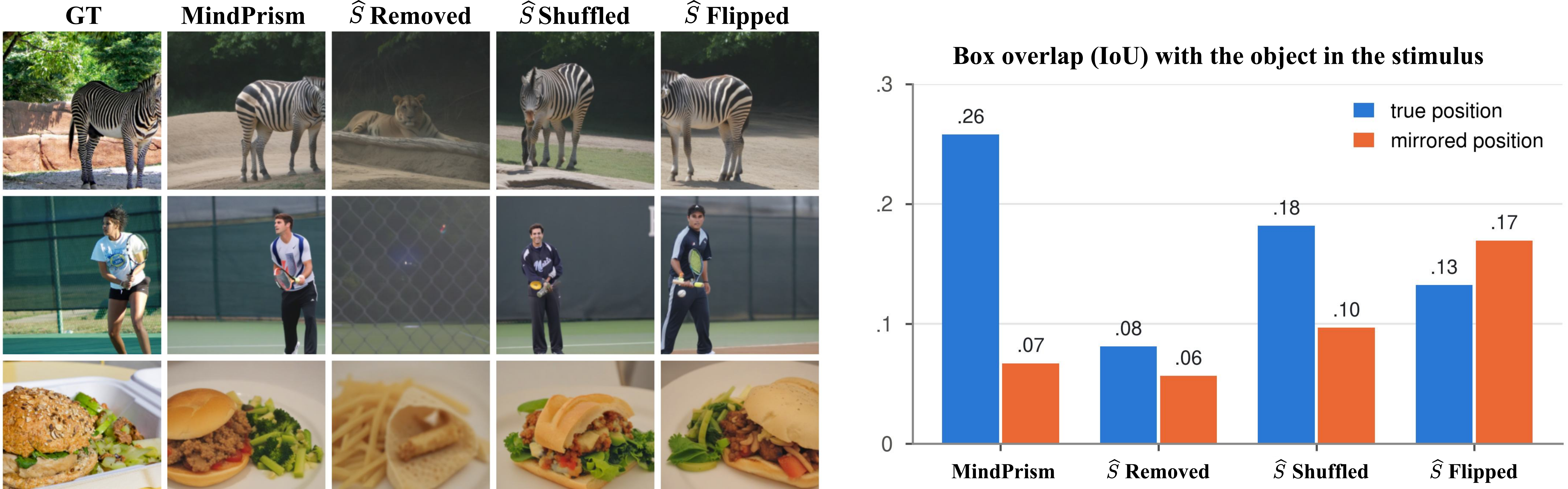}
\caption{\textbf{Token residuals control where objects are drawn.} Left: the predicted residual $\widehat S$ in the condition is removed, shuffled across token positions, or flipped left to right; the overall scene semantics $g$, the generator, and the Frequency Split Initialization stay fixed. Right: for ground-truth objects away from the image center, overlap (IoU) between the detected box and the true box (blue) or its left-right mirror (orange).}
\label{fig:spatial}
\end{figure*}

\paragraph{Role of the coarse-to-fine hierarchy.} 
To test whether coarse evidence reaches the fine categories and the image (Sec.~\ref{sec:ctof}), we run a diagnostic: at test time, we replace only the coarse probabilities $p_c$ with the coarse targets of the stimulus and compare with a decoder that receives the same $p_c$ but predicts the fine level independently (Parallel). The fine-category mAP read out from our condition rises by .084 and the CLIP-L of our reconstructions by .006, whereas Parallel changes little ($+.016$ and $+.000$). With its own predictions, our decoder yields a more accurate $g$ than a variant trained without any category label (cosine to the target .591 vs.\ .586, $p<.01$). Even this label-free variant exceeds the compared methods on all ten metrics (supplementary material), so the gains of MindPrism come from the decomposition and from FS (Table~\ref{tab:ablation}), not from category supervision; the hierarchy contributes a semantic condition that is readable at two levels and correctable from the coarse one.

\begin{figure*}[t]
\centering\includegraphics[width=\textwidth]{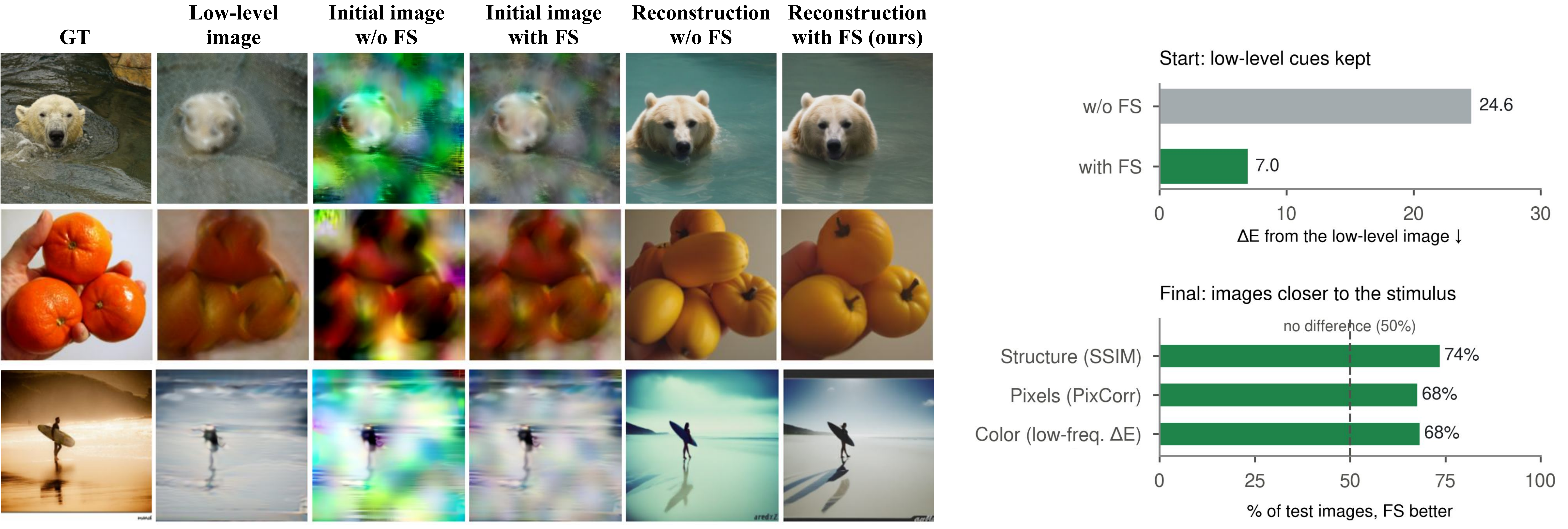}
\caption{\textbf{Frequency Split Initialization keeps the decoded layout and color.} Left: only the starting noise differs. Initial images are shown in a coarse view: the low-level latent plus the low-frequency part of the added noise, decoded. Right, top: color difference (CIELAB $\Delta E$) between the coarse start and the low-level image. Right, bottom: fraction of test images whose reconstruction is closer to the stimulus with FS than without it (4 subjects $\times$ 1,000 images; dashed line: no difference).}
\label{fig:fs}
\end{figure*}

\paragraph{Token residuals govern object placement.}
In the condition itself, $\widehat S$ matches the stimulus residual in direction as closely as regressed tokens~\cite{beliy2026brain} (cosine .283 vs.\ .282), but also in strength (norm ratio .98 vs.\ .31; supplementary material), and only at the correct positions: after shuffling its tokens, the cosine is .001. We then change only $\widehat S$ at test time and compare the boxes of the ground-truth objects detected in the reconstruction (Faster R-CNN~\cite{ren2016faster}) with their boxes in the stimulus (Fig.~\ref{fig:spatial}). Removing $\widehat S$ halves the detected objects (63\% to 32\%). Rearranging $\widehat S$ instead keeps the statistics the generator was tuned on: shuffling $\widehat S$ keeps the objects (62\%) but displaces them (IoU .26 to .18; .41 to .29 among the detected objects), so the residual tokens carry content and their arrangement carries layout. Flipping $\widehat S$ left to right moves the objects to the mirrored position, which they now overlap more than the true one (.17 vs.\ .13).

\paragraph{Initialization preserves perceptual correspondence.}
Fig.~\ref{fig:fs} compares the same pipeline with and without Frequency Split Initialization (FS). Color differences are measured as CIELAB $\Delta E$~\cite{robertson1977cie} after a Gaussian low-pass filter ($\sigma=6$ px). In the initial image, white noise paints colored blobs over the low-level image, which FS by construction leaves nearly intact (low-frequency $\Delta E$ of 24.6 vs.\ 7.0). The reconstructions inherit this difference (Fig.~\ref{fig:fs}, left). Without FS, they drift away from the low-level image: the fruits held in a hand turn into a larger pile, and the beach scene takes on a strong cyan cast. With FS, they keep its composition and colors. Over all test images, the reconstructions with FS are closer to the stimulus in structure, pixel correlation, and low-frequency color for 74\%, 68\%, and 68\% of the images, while their semantic similarity is nearly unchanged (Table~\ref{tab:ablation}). This is not a blur effect: blurring the reconstructions without FS to the sharpness of those with FS recovers only a tenth of the PixCorr gain, and FS helps most often where the low-level image is accurate. FS removes only 6.5\% of the noise energy, so we test whether its effect comes from the frequency content of the noise or from its amount (Table~\ref{tab:fs}). Gaussian noise reduced by the same energy recovers only 14\% of the PixCorr gain of FS, whereas FS restored to the full energy keeps 90\% of it (unrounded scores) and no longer lowers CLIP-L. Starting denoising later instead trades semantic accuracy for low-level fidelity: at the PixCorr of FS, it lowers CLIP-L and DINOv2 by .008 and .011. Details are in the supplementary material.

\begin{table}[t]
\caption{\textbf{Frequency content or amount of noise?} Start: $\Delta E$ between the coarse start and the low-level image. Energy matched: Gaussian noise scaled to the energy of the FS noise (93.5\%). Energy restored: FS noise scaled back to the energy of Gaussian noise.}
\centering\small\setlength{\tabcolsep}{1.7pt}
\begin{tabular}{lccccc}
\toprule
Starting noise & Start$\downarrow$ & PixCorr & SSIM & CLIP-L & DINO\\
\midrule
Gaussian & 24.6 & .375 & .493 & \textbf{.745} & \textbf{.466}\\
Gaussian, energy matched & 23.6 & .378 & .497 & .744 & .464\\
FS, energy restored & 7.2 & .397 & .498 & \textbf{.745} & \textbf{.466}\\
FS (ours) & \textbf{7.0} & \textbf{.400} & \textbf{.501} & .743 & .465\\
\bottomrule
\end{tabular}
\label{tab:fs}
\end{table}

%% file: sec/5_Conclusion.tex
\section{Conclusion}
\label{sec:conclusion}
We presented \textbf{MindPrism} for stimulus-faithful fMRI-to-image reconstruction. Its structured visual condition combines the overall scene semantics of the stimulus, decoded from coarse to fine categories, with token residuals whose pattern and strength are learned explicitly, so that it specifies both what the stimulus contains and where. Frequency Split Initialization removes only the low-frequency band of the noise added to the decoded low-level image and thereby preserves the recovered composition and color. With full training data, MindPrism outperforms the compared methods on all ten reconstruction metrics and recovers the objects of the stimulus more accurately. These results suggest that faithful reconstruction from brain activity benefits from conditions that describe where content appears, not only what it is, and from preserving the perceptual evidence already decoded.

%% file: sec/6_LLM.tex
\section{LLM Usage Statement}
We used LLM-based assistants (ChatGPT and Claude) to review and debug our training, inference, analysis, and evaluation code, and to check grammar and revise parts of the text we wrote. The authors verified all code, results, and text and take full responsibility for the content. In addition, a vision-language model, Qwen3-VL-8B~\cite{bai2025qwen3vltechnicalreport}, serves as an automatic judge in our evaluation and is not part of the proposed method: without seeing the stimulus, it names the category of each reconstruction, and given the stimulus and two reconstructions, it chooses the one that is closer to the stimulus (Sec.~\ref{sec:implementation} and supplementary material).

%% file: sec/X_suppl.tex
\clearpage
\setcounter{page}{1}
\maketitlesupplementary

\section{Data and Preprocessing}
\label{sec:supp_data} We use single-trial responses preprocessed as in the Brain-IT pipeline~\cite{beliy2026brain}, z-scored per subject. Table~\ref{tab:supp_data} lists the number of scan sessions, input dimensions $V_s$, training images, and training trials of each subject. Subjects 1, 2, 5, and 7 completed all 40 sessions and viewed each of their 9,000 training images three times; subjects 3, 4, 6, and 8 completed fewer sessions and contribute only to training. Over the eight subjects, the training set contains 69,566 unique images and 191,882 trials. The 1,329 image identities of the subject-1 validation set are excluded from supervised fitting, which leaves 68,237 unique training images; this validation set is used for checkpoint selection and for the choice of $\tau$. The 1,000 test images are shared by all subjects, and their responses are averaged over the three presentations. They are excluded from the training data of all eight subjects, and the unlabeled COCO images used for the synthetic fMRI do not overlap with the NSD stimuli. The reference $\mu$, the class prototypes, the category target classifiers, and the evaluation readouts are computed from training images only. During training, each real sample is the mean of a random non-empty subset of the trials of its image.

 As in prior work~\cite{beliy2026brain}, training additionally uses synthetic fMRI responses that the Brain-IT encoder predicts for 123,178 unlabeled COCO images for all eight subjects. Each batch of 256 samples contains 12 real and 20 synthetic samples per subject. In the one-hour setting, each evaluated subject contributes only its first scan session (Table~\ref{tab:main}, bottom).

\begin{table}[t]
\caption{\textbf{Training data per subject.} Sessions completed, input dimension $V_s$, unique training images, and training trials, before the 1,329 validation image identities are removed. Subjects 1, 2, 5, and 7 are evaluated.}
\centering\small\setlength{\tabcolsep}{5pt}
\begin{tabular}{lrrrr}
\toprule
Subject & Sessions & $V_s$ & Images & Trials\\
\midrule
1 & 40 & 39,548 & 9,000 & 27,000\\
2 & 40 & 39,548 & 9,000 & 27,000\\
3 & 32 & 39,548 & 8,481 & 21,629\\
4 & 30 & 39,548 & 8,302 & 20,312\\
5 & 40 & 39,548 & 9,000 & 27,000\\
6 & 32 & 39,198 & 8,481 & 21,629\\
7 & 40 & 39,548 & 9,000 & 27,000\\
8 & 30 & 39,511 & 8,302 & 20,312\\
\bottomrule
\end{tabular}
\label{tab:supp_data}
\end{table}

\section{Implementation Details}
\label{sec:supp_impl}

The code for training, reconstruction, and evaluation with the ten metrics is included in the supplementary material.

\paragraph{Category targets.}
The category targets $q_c$ and $q_f$ are soft presence probabilities of the 12 COCO supercategories and the 80 COCO categories; they are the targets of the two classification heads. Since the 123,178 unlabeled COCO images of the synthetic fMRI have no annotations, we obtain the targets of every image from the image itself: two multi-label logistic classifiers read the token mean of its CLIP features. The classifiers are trained on the labeled training images with crop-aware COCO presence labels (a category is present when at least 50\% of one of its objects lies within the NSD crop and covers at least 0.2\% of it; a category whose objects only partly fall inside the crop is left out) and are temperature-calibrated. To ensure that the targets of the training images are not fitted to their own labels, we use five-fold cross-fitting: each labeled training image receives the prediction of the classifier trained without it, and all other images (the unlabeled COCO images and the test images) receive the mean of the five classifiers. Test images are never used to fit the classifiers. In the test-time interventions of Sec.~\ref{sec:ablation}, the coarse-category target probabilities of Fig.~\ref{fig:ctof} are these targets of the test stimulus.

\paragraph{Coarse prototypes.}
For each supercategory $k$, the prototype $M_k$ is the $q_{c,k}$-weighted mean of the centered target $Z$ over the NSD training images and the unlabeled COCO images; the test images are excluded. The coarse target of an image is $T_c=\sum_k \tilde q_{c,k} M_k$, where $\tilde q_c$ is $q_c$ normalized to sum to one.

\paragraph{Teacher forcing and selection.}
In the first half of the 120 training epochs, the coarse inputs of the Fine Estimator ($p_c$ and $R_c$) and the fine probabilities that guide its token head are replaced by their targets with a probability that decreases linearly from 1 to 0; afterwards, the model always uses its own (detached) predictions, as at test time. On the validation set, we select the classification heads with the lowest binary cross-entropy, the token heads with the highest cosine similarity to their targets, and the temperatures of the category probabilities with the lowest binary cross-entropy.

\paragraph{Optimization.}
Our implementation uses PyTorch and a single NVIDIA B200 GPU. The residual MLP blocks use dropout 0.3. The coarse-to-fine decoder is trained for 120 epochs using AdamW (learning rate $3\times10^{-4}$, weight decay 0.05, $\lambda_{\cos}=0.1$). The Spatial Estimator is initialized from the trunk of this decoder and trained for 40 epochs (learning rates $10^{-4}$ for the trunk and $3\times10^{-4}$ for the token head). Both stages use batches of 256 samples balanced across subjects. With the decoders frozen, the denoising network is fine-tuned for five epochs on coarse-to-fine conditions and four epochs on the full condition (AdamW, learning rate $10^{-5}$, batch size 64). MindPrism and Brain-IT use the same low-level branch.

\paragraph{Variants without the Spatial Estimator.}
The variants without the Spatial Estimator in Table~\ref{tab:ablation} condition the generator on the token arrays of the Semantic Encoder branch, and use a generator fine-tuned on this condition with the same recipe. Their token residual is the weak one that a squared-error objective leaves (Sec.~\ref{sec:supp_sploss}).

\section{Baselines}
\label{sec:supp_baselines}
All methods are evaluated with one evaluator on the same test images, with one reconstruction per stimulus. \textbf{MindEye2}: released checkpoints of each subject, for the full-data and the one-hour setting. \textbf{Brain-IT}: the model is retrained with the official code and data, including the synthetic fMRI of the 123,178 unlabeled COCO images. \textbf{NeuroPictor}: reconstructions released by its authors, which cover 982 of the 1,000 test images; restricted to these 982 images, the values of the other methods in Table~\ref{tab:main} change by at most .001. \textbf{MindTuner} has no public code; our re-implementation does not reach its published numbers (Table~\ref{tab:supp_published}), so its rows are a lower bound.

Table~\ref{tab:supp_published} compares our evaluation with the published numbers. For the methods evaluated from released models, released reconstructions, or the official code, the two-way identification, EfficientNet, and SwAV metrics agree within .007 (.012 for the SwAV distance of MindEye2). PixCorr agrees within .009, and SSIM is higher in our evaluation for every method. MindPrism starts from the same low-level images as our Brain-IT rows, so the low-level branch enters both methods under identical conditions. The results of MindPrism in Table~\ref{tab:main} are also better than the published numbers of every compared method on all eight metrics.

\paragraph{One-hour setting.} We retrain MindPrism and Brain-IT (official code) in a one-hour setting: the four evaluated subjects are reduced to their first scan session at the same time, including the Brain-IT encoder that produces the synthetic fMRI and the low-level branch. The Brain-IT and MindPrism rows thus share one protocol and are compared with each other. MindEye2 (released one-hour checkpoints) and our MindTuner re-implementation instead adapt a model pretrained on the full data of the other seven subjects, as do the published one-hour results of Brain-IT (PixCorr .331, CLIP 93.0\%); this is a less strict setting, so absolute numbers are not comparable across the two protocols.

\begin{table}[t]
\caption{\textbf{Published numbers and our evaluation} (full data, mean over subjects 1, 2, 5, and 7). Pub.: as reported in the respective paper. Ours: Table~\ref{tab:main}. $^\dagger$Our re-implementation.}
\centering\small\setlength{\tabcolsep}{1.1pt}
\begin{tabular}{llrrrrrrrr}
\toprule
Method & & Pix. & SSIM & Al(2) & Al(5) & Inc. & CLIP & Eff. & SwAV\\
\midrule
MindEye2 & Pub. & .322 & .431 & .961 & .986 & .954 & .930 & .619 & .344\\
 & Ours & .329 & .463 & .965 & .986 & .952 & .923 & .624 & .356\\
NeuroPictor & Pub. & .229 & .375 & .965 & .984 & .945 & .933 & .639 & .350\\
 & Ours & .233 & .408 & .965 & .983 & .949 & .929 & .636 & .349\\
MindTuner$^\dagger$ & Pub. & .322 & .421 & .958 & .988 & .956 & .938 & .612 & .340\\
 & Ours & .316 & .466 & .948 & .980 & .940 & .908 & .665 & .386\\
Brain-IT & Pub. & .386 & .486 & .984 & .995 & .973 & .964 & .564 & .320\\
 & Ours & .377 & .496 & .988 & .995 & .975 & .963 & .564 & .322\\
\bottomrule
\end{tabular}
\label{tab:supp_published}
\end{table}

\section{Evaluation Details}
\label{sec:supp_eval}

\paragraph{Category readouts.}
The readouts of Table~\ref{tab:semantic} are multi-label logistic regressions trained on the token-mean CLIP features of the training stimuli with COCO presence labels; a supercategory is present if any of its categories is present. They are applied to the predicted condition of each method and to the CLIP embedding of its reconstruction. mAP averages the average precision over categories, and fine top-1 is the fraction of images whose top-ranked fine category is the largest object of the stimulus. The classifiers have one setting, the strength of their L2 regularization. We evaluate six strengths, and at each of them MindPrism has the highest coarse and fine mAP from the condition and from the reconstruction; Table~\ref{tab:semantic} shows each method at its best strength.

\paragraph{Conditions of the compared methods.}
The condition readouts of Table~\ref{tab:semantic} and the token similarity in Fig.~\ref{fig:overview} use the tokens that the generator of each method receives. For Brain-IT, these are the outputs of its predictor after the second training stage, which is trained jointly with the generator and leaves the CLIP space. The token residuals in Sec.~\ref{sec:ablation} are instead compared with its first-stage predictor, which regresses the CLIP tokens, so that a weak residual is not confused with this change of representation. These first-stage tokens agree with the residual of the stimulus as well as ours (cosine .282), but their residual is weak (strength .31, token similarity .49, against .15 for the stimulus), as with the squared error in Table~\ref{tab:supp_sploss}; their readouts remain below MindPrism (coarse mAP .825, fine mAP .599). After the second stage, the agreement is .220 and the strength .35.

\paragraph{Examples and numbers in Fig.~\ref{fig:overview}.}
The examples of Fig.~\ref{fig:overview} are test images chosen for illustration. Its middle row reports the token similarity of Table~\ref{tab:supp_sploss}, the mean pairwise cosine between the tokens of a condition over the test images: .15 for the stimulus, .74 for the regressed condition tokens~\cite{beliy2026brain}, and .11 for MindPrism. The fine errors of its top row are analyzed in Sec.~\ref{sec:supp_hierarchy}.

\paragraph{Object detection.}
We use Mask2Former~\cite{cheng2021mask2former} trained for COCO panoptic segmentation and keep detections with a score of at least .5. The reference objects of a stimulus are its COCO categories with an instance covering at least 1\% of the image. Recall is the fraction of reference categories detected in the reconstruction, and mAP ranks the categories by their highest detection score, without a threshold. In Table~\ref{tab:semantic}, detection is evaluated on the test images available for every method.

\paragraph{Caption-based evaluation.}
The readouts, the detector, and the category question of the vision-language model rely on category lists, and the first two on the COCO categories that also supervise our decoder. As a measure without a category list, we compare each reconstruction with the five human COCO captions of its stimulus, which are not used in training, in the embedding space of the OpenAI CLIP ViT-L/14 encoders, which differs from the OpenCLIP space of our condition. Caption similarity is the comparison between the reconstruction and the caption embedding of its own stimulus, and caption two-way identification is the fraction of other test stimuli whose captions are less similar to it (chance .5). MindPrism is highest in both measures (Table~\ref{tab:supp_caption}); the 95\% confidence intervals of its differences to every other method exclude zero (against Brain-IT, two-way $+.005$ $[.002, .007]$).

\begin{table}[t]
\caption{\textbf{Caption-based evaluation.} Similarity between reconstructions and the human captions of the stimuli (CLIP ViT-L/14), mean over subjects 1, 2, 5, and 7. Stimulus: the stimuli themselves. $^\dagger$Our re-implementation. $^\ddagger$982 images.}
\centering\small\setlength{\tabcolsep}{6pt}
\begin{tabular}{lrr}
\toprule
Method & Caption sim.$\uparrow$ & Caption two-way$\uparrow$\\
\midrule
MindEye2 & .218 & .950\\
NeuroPictor$^\ddagger$ & .220 & .956\\
MindTuner$^\dagger$ & .207 & .940\\
Brain-IT & .229 & .976\\
MindPrism (Ours) & \textbf{.232} & \textbf{.981}\\
\midrule
Stimulus & .289 & .999\\
\bottomrule
\end{tabular}
\label{tab:supp_caption}
\end{table}

\paragraph{Vision-language judge.}
Without seeing the stimulus, Qwen3-VL-8B~\cite{bai2025qwen3vltechnicalreport} assigns each reconstruction to one of 38 semantic groups or to ``other''; the answer is correct if the stimulus supports this group, and unparseable or low-confidence answers count as wrong. For the pairwise judgments, the model sees the stimulus and two reconstructions and chooses the closer one; every pair is shown in both orders and the two probabilities are averaged, so that a preference for one position cancels out. MindPrism is preferred over every compared method in both data settings (Table~\ref{tab:supp_vlm}).

\begin{table}[t]
\caption{\textbf{Pairwise judgments of the vision-language model.} Probability that the MindPrism reconstruction is judged closer to the stimulus than that of the other method (chance: .5), mean over both presentation orders and over subjects 1, 2, 5, and 7, with 95\% bootstrap confidence intervals. $^\dagger$Our re-implementation. $^\ddagger$982 images.}
\centering\small\setlength{\tabcolsep}{4pt}
\begin{tabular}{lcc}
\toprule
MindPrism vs. & Full data & One hour\\
\midrule
MindEye2 & .775 [.765, .785] & .711 [.699, .722]\\
NeuroPictor$^\ddagger$ & .736 [.725, .748] & --\\
MindTuner$^\dagger$ & .835 [.826, .844] & .793 [.783, .803]\\
Brain-IT & .556 [.544, .568] & .566 [.554, .578]\\
\bottomrule
\end{tabular}
\label{tab:supp_vlm}
\end{table}

\paragraph{Faster R-CNN analyses.}
The analyses of Sec.~\ref{sec:ablation} use the torchvision Faster R-CNN~\cite{ren2016faster} trained on COCO. The detection F1 in Table~\ref{tab:supp_answers} compares the categories detected in a reconstruction with those of the stimulus. For the residual interventions (Fig.~\ref{fig:spatial}, Table~\ref{tab:supp_residuals}), each category of the stimulus is represented by its largest visible instance covering at least 1\% of the image. An object counts as found if a box of its category is detected, and as off-center if the center of its box lies at least 12\% of the image width left or right of the image center (3,688 objects, 1,944 of them off-center).

\paragraph{Statistics.}
For each test image, metrics are averaged over the four subjects. Differences are tested with a two-sided paired bootstrap over test images, with Holm correction within each family of comparisons. One reconstruction is generated per stimulus; the range over three generation seeds of MindPrism is at most .006 on every metric and smaller than the difference to the next best method in Table~\ref{tab:main}, and FS improves PixCorr and SSIM for each seed.

\section{Results per Subject}
\label{sec:supp_subjects} Table~\ref{tab:supp_persubj} lists the full-data results of Table~\ref{tab:main} for each evaluated subject. MindPrism is better than Brain-IT in PixCorr, SSIM, CLIP two-way identification, EfficientNet, SwAV, and CLIP-L in every subject.

\begin{table*}[t]
\caption{\textbf{Results per evaluated subject} (full training data, 1,000 test images each).}
\centering\small\setlength{\tabcolsep}{5.5pt}
\begin{tabular}{llrrrrrrrrrr}
\toprule
Subject & Method & PixCorr$\uparrow$ & SSIM$\uparrow$ & Alex(2)$\uparrow$ & Alex(5)$\uparrow$ & Inc.$\uparrow$ & CLIP$\uparrow$ & Eff.$\downarrow$ & SwAV$\downarrow$ & CLIP-L$\uparrow$ & DINO$\uparrow$\\
\midrule
1 & Brain-IT & .439 & .504 & .998 & .998 & .984 & .969 & .545 & .301 & .741 & .465\\
 & MindPrism & .453 & .510 & .997 & .998 & .984 & .976 & .527 & .292 & .751 & .484\\
\midrule
2 & Brain-IT & .396 & .500 & .996 & .998 & .976 & .965 & .552 & .313 & .733 & .461\\
 & MindPrism & .417 & .506 & .993 & .997 & .977 & .966 & .545 & .303 & .741 & .457\\
\midrule
5 & Brain-IT & .334 & .491 & .980 & .993 & .971 & .965 & .571 & .331 & .736 & .443\\
 & MindPrism & .369 & .496 & .985 & .996 & .983 & .977 & .532 & .297 & .749 & .481\\
\midrule
7 & Brain-IT & .337 & .489 & .978 & .991 & .967 & .953 & .588 & .343 & .724 & .430\\
 & MindPrism & .360 & .494 & .983 & .994 & .971 & .962 & .567 & .321 & .730 & .438\\
\bottomrule
\end{tabular}
\label{tab:supp_persubj}
\end{table*}

\section{AlexNet Metrics with One Hour of Data}
\label{sec:supp_alex} With one hour of data, MindPrism is below Brain-IT on AlexNet(2) and AlexNet(5) and higher on the other eight metrics (Table~\ref{tab:main}). Table~\ref{tab:supp_alex} relates the two metrics to the components of MindPrism. FS is not the cause: with either amount of data, the Gaussian start leaves both metrics nearly unchanged and lowers only PixCorr and SSIM. The token residual is: with full data, removing the Spatial Estimator lowers AlexNet(2) from .990 to .983, below Brain-IT, and with one hour of data the direction of the predicted residual agrees much less with that of the stimulus (.185 instead of .283), while its strength stays at that of the stimulus. Weakening the residual at test time lowers the AlexNet metrics further (AlexNet(2) .902 at half strength and .778 without it) and CLIP-L much less (.651 to .615 without it), so the residual still carries local detail of the stimulus, only less of it. Since the generator was adapted to the full-strength residual, these test-time variants show the direction of the effect rather than the best trade-off. Both methods use the same low-level image.

\begin{table*}[t]
\caption{\textbf{AlexNet metrics and the token residual.} Mean over subjects 1, 2, 5, and 7 on 1,000 test images. Agreement and strength: cosine and norm ratio between the predicted residual $\widehat S$ and that of the stimulus. Full-data rows are the ablation of Table~\ref{tab:ablation}. One-hour MindPrism rows use the same generator and seeds and differ only in the start or in the scale of $\widehat S$ at test time.}
\centering\small\setlength{\tabcolsep}{5pt}
\begin{tabular}{llrrrrrrr}
\toprule
Data & Model & Agreement & Strength & PixCorr$\uparrow$ & SSIM$\uparrow$ & Alex(2)$\uparrow$ & Alex(5)$\uparrow$ & CLIP-L$\uparrow$\\
\midrule
Full data & MindPrism & .283 & .98 & .400 & .501 & .990 & .996 & .743\\
 & Gaussian start (w/o FS) & .283 & .98 & .375 & .493 & .990 & .996 & .745\\
 & w/o Spatial Estimator & .252 & .31 & .388 & .505 & .983 & .994 & .740\\
 & Brain-IT & .221 & .35 & .377 & .496 & .988 & .995 & .734\\
\midrule
One hour & MindPrism & .185 & .99 & .285 & .483 & .931 & .963 & .651\\
 & Gaussian start (w/o FS) & .185 & .99 & .257 & .470 & .932 & .961 & .652\\
 & residual $\times 0.5$ & .185 & .49 & .288 & .492 & .902 & .948 & .648\\
 & residual $\times 0$ & -- & .00 & .277 & .509 & .778 & .834 & .615\\
 & Brain-IT & .123 & .36 & .263 & .457 & .959 & .970 & .633\\
\bottomrule
\end{tabular}
\label{tab:supp_alex}
\end{table*}

\section{Averaging the Spatial Estimators}
\label{sec:supp_spatial} MindPrism averages five Spatial Estimators that differ only in the training seed. Each is applied with four Monte Carlo dropout passes, and the 20 predictions of $\widehat S$ are averaged and rescaled to their mean norm, since averaging alone would shrink the components on which they disagree. The condition statistics in the main text (agreement .283, strength .98) refer to this average; a single estimator gives .268 and .98 (Table~\ref{tab:supp_sploss}). Here we test whether the gains of MindPrism depend on this averaging.

\paragraph{Single estimator.}
We replace the average with the single estimator that is best on the validation set, applied once without dropout, and fine-tune a generator on its condition with the recipe of the main model. With this single estimator, MindPrism still exceeds Brain-IT on all ten metrics, as with the average (Table~\ref{tab:supp_single}; CLIP-L gain .0081 vs.\ .0094), and the vision-language model recognizes about as many of its reconstructions (76.1\% vs.\ 76.5\% with the average, $p=.74$; Brain-IT 73.6\%). The five estimators are nearly equally accurate, and the one that is best on the validation set is also best on the test set, so this result does not rest on a favorable seed. Averaging itself adds significant gains in AlexNet(2) and SwAV; the choice between the single estimator and the average was made on the validation set before testing, where the average was better on three of the eight standard metrics.

\begin{figure}[t]
\centering\includegraphics[width=\linewidth]{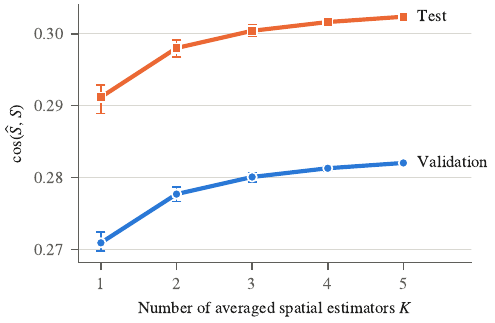}
\caption{\textbf{Accuracy of $\widehat S$ versus the number of averaged Spatial Estimators $K$} (subject 1). For each $K$, every subset of $K$ of the five estimators is averaged with the rule of the main model; markers show the mean over subsets and bars their range.}
\label{fig:supp_k}
\end{figure}

\paragraph{Number of estimators.}
Fig.~\ref{fig:supp_k} averages every subset of $K$ of the five estimators on subject 1. The cosine between $\widehat S$ and $S$ rises with $K$ and levels off at four to five, on both the validation (.271 to .282) and the test set (.291 to .302); every single estimator is below the average of five ($p<.001$).

\paragraph{Cost.}
Computing the condition, including the 20 passes of the estimators, takes about 4\,ms per image, under 2\% of the time of the generator.

\begin{table*}[t]
\caption{\textbf{One versus five Spatial Estimators.} Mean over subjects 1, 2, 5, and 7 on 1,000 test images. The single estimator is the one that is best on the validation set; its generator is fine-tuned on its own condition with the recipe of the main model. Bold: best value at the shown precision.}
\centering\small\setlength{\tabcolsep}{4.2pt}
\begin{tabular}{lrrrrrrrrrrc}
\toprule
Method & PixCorr$\uparrow$ & SSIM$\uparrow$ & Alex(2)$\uparrow$ & Alex(5)$\uparrow$ & Inc.$\uparrow$ & CLIP$\uparrow$ & Eff.$\downarrow$ & SwAV$\downarrow$ & CLIP-L$\uparrow$ & DINO$\uparrow$ \\
\midrule
Brain-IT & .377 & .496 & .988 & .995 & .975 & .963 & .564 & .322 & .734 & .449 \\
MindPrism, one estimator & .398 & \textbf{.503} & .989 & \textbf{.996} & \textbf{.979} & \textbf{.970} & .545 & .305 & .742 & \textbf{.466} \\
MindPrism, average of five & \textbf{.400} & .501 & \textbf{.990} & \textbf{.996} & \textbf{.979} & \textbf{.970} & \textbf{.543} & \textbf{.303} & \textbf{.743} & .465 \\
\bottomrule
\end{tabular}
\label{tab:supp_single}
\end{table*}

\section{Loss of the Spatial Estimator}
\label{sec:supp_sploss} Eq.~\eqref{eq:spatial} supervises the direction and the strength of the token residual separately. Table~\ref{tab:supp_sploss} compares it with a squared error between $\widehat S$ and $S$, the squared error combined with a cosine term as in Eq.~\eqref{eq:align}, and the cosine term alone. Only the training loss differs; each loss trains one Spatial Estimator as in the main model, used alone, so the last row of Table~\ref{tab:supp_sploss} is the single-estimator model of Table~\ref{tab:supp_single}.

\paragraph{Condition.}
All four losses recover the direction of the residual equally well (cosine .266--.269) but differ in its strength. With a squared error, with or without the cosine term, the predicted residual has only a third of the strength of the residual of the stimulus, and its tokens become similar to one another (token similarity .473--.488, against .15 for the stimulus), as for the regressed tokens~\cite{beliy2026brain} (strength .31, token similarity .49; Sec.~\ref{sec:supp_eval}); with the cosine term alone, the residual is weaker still. Only the loss of Eq.~\eqref{eq:spatial} brings the strength and the token similarity close to those of the stimulus (.98 and .11). A second training seed gives the same pattern.

\paragraph{Reconstructions.}
For each alternative loss, we re-tune the generator on the resulting condition with the recipe of the main model and reconstruct the test images of the four subjects. The loss of Eq.~\eqref{eq:spatial} is significantly better than the squared error on five of the eight standard metrics (PixCorr, SSIM, AlexNet(2), AlexNet(5), and SwAV), than the squared error with the cosine term on three (SSIM, AlexNet(5), and SwAV), and than the cosine term alone on two (SSIM and SwAV), and worse on none. Even a generator re-tuned to a weaker residual thus follows the stimulus less closely. With each alternative loss, MindPrism still exceeds Brain-IT significantly on five or six of the eight standard metrics and in CLIP-L ($+.007$ to $+.009$) and is worse on none; with the loss of Eq.~\eqref{eq:spatial}, it does so on seven (Table~\ref{tab:supp_single}).

\begin{table*}[t]
\caption{\textbf{Loss of the Spatial Estimator.} Squared error + cosine: the form of Eq.~\eqref{eq:align}. One estimator per loss, used alone (the last row is the one-estimator model of Table~\ref{tab:supp_single}); mean over subjects 1, 2, 5, and 7 on 1,000 test images. Agree: agreement cosine between $\widehat S$ and $S$; strength: $\|\widehat S\|/\|S\|$; Tok sim.: token similarity, mean pairwise cosine between the tokens of $\widehat C-\mu$ (.15 for the stimulus). Reconstructions use a generator re-tuned to each condition.}
\centering\small\setlength{\tabcolsep}{1.4pt}
\begin{tabular}{lcccrrrrrrrrrrc}
\toprule
& \multicolumn{3}{c}{Condition} & \multicolumn{10}{c}{Reconstruction} & \\
\cmidrule(lr){2-4}\cmidrule(lr){5-14}
Loss & Agree & Strength & Tok sim. & PixCorr$\uparrow$ & SSIM$\uparrow$ & Alex(2)$\uparrow$ & Alex(5)$\uparrow$ & Inc.$\uparrow$ & CLIP$\uparrow$ & Eff.$\downarrow$ & SwAV$\downarrow$ & CLIP-L$\uparrow$ & DINO$\uparrow$\\
\midrule
Squared error & .266 & .324 & .488 & .394 & .500 & .986 & .995 & .976 & .970 & .548 & .309 & .742 & .462\\
Squared error + cosine & .268 & .334 & .473 & .397 & .499 & .987 & .995 & .979 & .969 & .548 & .308 & .741 & .463\\
Cosine only & .269 & .234 & .626 & .398 & .502 & .987 & .996 & .978 & .970 & .548 & .310 & .743 & .465\\
Cosine + log-norm (ours) & .268 & .982 & .114 & .398 & .503 & .989 & .996 & .979 & .970 & .545 & .305 & .742 & .466\\
\bottomrule
\end{tabular}
\label{tab:supp_sploss}
\end{table*}

\section{Coarse and Fine Categories: Errors and CLIP Space}
\label{sec:supp_hierarchy} The coarse-to-fine decoder follows two observations.

\paragraph{Fine errors remain within the correct coarse category.}
We apply the fine readout of Table~\ref{tab:semantic} to the conditions predicted from fMRI by two methods without a category hierarchy, MindEye2 and Brain-IT. When the top-ranked fine category is wrong, it still belongs to a coarse category of the stimulus in 61\% and 60\% of the cases, against 13\% and 12\% for a wrong category drawn at random with the method's own frequencies of top-ranked categories (mean over the four subjects).

\begin{figure}[t]
\centering\includegraphics[width=\linewidth]{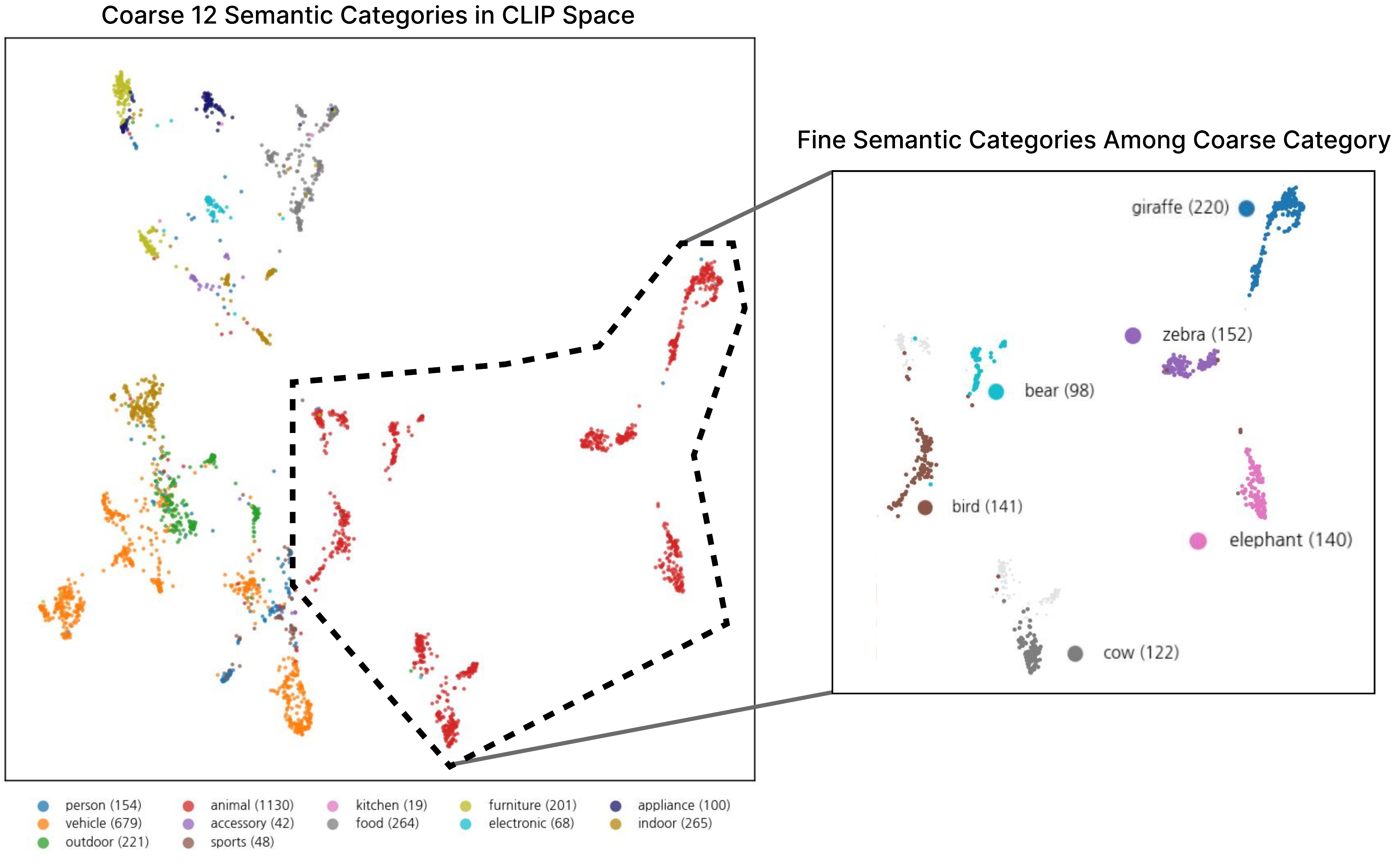}
\caption{\textbf{Coarse and fine categories in the CLIP space.} UMAP of the token-mean CLIP features of the stimuli whose objects all belong to one coarse category, colored by the largest object. Left: coarse categories. Right: fine categories in the animal region.
}
\label{fig:hierarchy}
\end{figure}

\paragraph{Fine categories cluster within their coarse category.}
Figure~\ref{fig:hierarchy} shows the CLIP features of stimuli. Images of the same coarse category lie together, and inside this region each fine category forms its own cluster. Among the training stimuli of subject 1, each assigned to the category of its largest annotated object, the nearest neighbor of an image has the same coarse category in 75\% of the cases (29\% expected from the label frequencies), and among the images of its coarse category the nearest neighbor has the same fine category in 75\% (19\% expected).

\section{Coarse-to-Fine Hierarchy: Additional Results}
\label{sec:supp_ctof}

\begin{figure*}[t]
\centering\includegraphics[width=\textwidth]{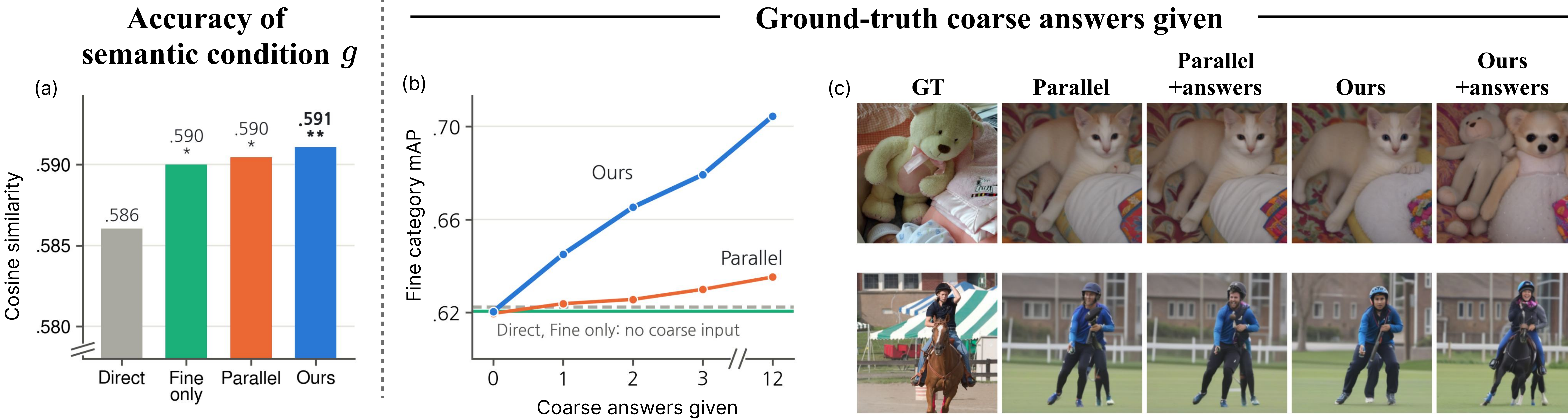}
\caption{\textbf{Role of the coarse-to-fine hierarchy.} Only the decoder of $g$ differs: Direct (no categories), Fine only (fine categories), Parallel (coarse and fine categories predicted independently), and ours (Fine Estimator conditioned on the coarse prediction). (a) Cosine between the predicted and the target $g$; asterisks: higher than Direct ($^*p<.05$, $^{**}p<.01$). (b, c) Only coarse answers given, i.e., the coarse probabilities $p_c$ replaced with the coarse targets of the stimulus: (b) fine-category mAP of the condition $\mu+g$ versus the number of coarse answers; (c) reconstructions without and with the coarse answers. The coarse answers have a substantially stronger effect of fine-category predictions and reconstructions in our hierarchical decoder.}
\label{fig:ctof}
\end{figure*}

\paragraph{Role of the hierarchy.}
The coarse-to-fine decoder is not the primary source of improvements in the average reconstruction metrics: the gains of MindPrism over the compared methods come from the decomposition of the condition and from FS (Table~\ref{tab:ablation}), and they remain when $g$ is decoded without any category label (below). What the hierarchy adds is an explicit semantic decision: $g$ is built from predicted coarse and fine category probabilities, which can be read before generation, and a corrected coarse decision is carried to the fine categories, to $g$, and to the image. The following results test these properties.

\paragraph{Decoders.}
The four decoders of $g$ in Fig.~\ref{fig:ctof} share the Semantic Encoder architecture, data, schedule, teacher forcing, and selection rules, and differ only in how categories enter the prediction of $g$. Direct predicts $Z$ with one token head from $h$ and has no category losses. Fine only adds the embedding of the predicted fine probabilities to the input of this token head. Parallel predicts $T_c$ from $h$ and the coarse probabilities, and $Z-T_c$ from $h$ and the fine probabilities, with both classification heads reading $h$ only. All decoders except Direct are trained with the same category losses, and the  Spatial Estimator, generator, and initialization are those of MindPrism.

\paragraph{Own predictions.}
With their own predictions (Fig.~\ref{fig:ctof}a), the three decoders that take category decisions as input predict $g$ more accurately than Direct (cosine to the target .590--.591 vs.\ .586, for both training seeds) and learn it faster: in both seeds, they reach the best validation cosine of Direct within 25--36 of the 120 training epochs, whereas Direct needs 92--104. The final reconstructions of the four decoders are comparable (Table~\ref{tab:supp_ctof}; all ten metrics within .006 of each other). Each decoder, including Direct, which is trained without any category label, exceeds Brain-IT, the strongest of the compared methods, on all ten metrics, so the gains of MindPrism over the compared methods do not depend on category supervision. In all four models, the Spatial Estimator starts from the encoder of our semantic decoder, which is trained with category labels. Retrained from the encoder of Direct instead, so that no category label enters the condition at all, it still yields reconstructions that do not differ from ours on any of the eight standard metrics or in CLIP-L (one estimator each, same generator).

\begin{table*}[t]
\caption{\textbf{Final reconstructions with different decoders of $g$.} Mean over subjects 1, 2, 5, and 7 on 1,000 test images; only the decoder of $g$ differs. VLM: accuracy of the vision-language judge. cos: cosine between the predicted and the target overall semantics $g$. Direct is trained without category labels. Brain-IT is shown for reference.}
\centering\small\setlength{\tabcolsep}{4.5pt}
\begin{tabular}{lrrrrrrrrrrrr}
\toprule
Decoder of $g$ & PixCorr$\uparrow$ & SSIM$\uparrow$ & Alex(2)$\uparrow$ & Alex(5)$\uparrow$ & Inc.$\uparrow$ & CLIP$\uparrow$ & Eff.$\downarrow$ & SwAV$\downarrow$ & CLIP-L$\uparrow$ & DINO$\uparrow$ & VLM$\uparrow$ & cos$\uparrow$\\
\midrule
Brain-IT & .377 & .496 & .988 & .995 & .975 & .963 & .564 & .322 & .734 & .449 & .722 & --\\
\midrule
Direct & .401 & .502 & .990 & .996 & .981 & .972 & .539 & .301 & .745 & .470 & .749 & .586\\
Fine only & .400 & .502 & .990 & .997 & .979 & .971 & .542 & .303 & .743 & .466 & .742 & .590\\
Parallel & .400 & .501 & .990 & .996 & .980 & .972 & .542 & .303 & .744 & .467 & .745 & .590\\
Ours & .400 & .501 & .990 & .996 & .979 & .970 & .543 & .303 & .743 & .465 & .745 & .591\\
\bottomrule
\end{tabular}
\label{tab:supp_ctof}
\end{table*}

\begin{figure*}[t]
\centering\includegraphics[width=\textwidth]{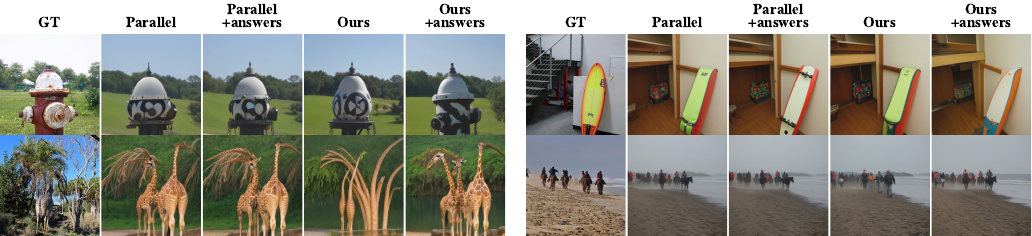}
\caption{\textbf{Coarse answers: further examples.} Stimuli for which the coarse answers overturn a coarse decision of the model; all 12 coarse probabilities are replaced with the coarse targets of the stimulus. Columns as in Fig.~\ref{fig:ctof}c.}
\label{fig:supp_ctof_qual}
\end{figure*}

\paragraph{Effect of the coarse category answers on the reconstruction.}
Table~\ref{tab:supp_answers} quantifies the change of the reconstructions when the coarse probabilities are replaced with the coarse targets of the stimulus (Sec.~\ref{sec:ablation}). In the condition, the gain in fine mAP grows with the number of answers (Fig.~\ref{fig:ctof}b; with all twelve, $+.084$ for ours and $+.016$ for Parallel). A single answer is one yes/no question about the coarse category of which the model is least certain, such as an observer could answer; with it, our reconstructions improve in CLIP-L, DINOv2, detection F1, and the fine-category mAP of the reconstruction, whereas those of Parallel do not change significantly in any of these measures. With all 12 answers, our gains grow and the vision-language accuracy rises by 1.7 percentage points; Parallel improves only slightly in DINOv2. Fig.~\ref{fig:ctof}c and Fig.~\ref{fig:supp_ctof_qual} show stimuli for which the answers overturn a wrong coarse decision of the model: our reconstruction moves to the content of the stimulus, whereas that of Parallel remains the same.

\begin{table*}[t]
\caption{\textbf{Change of the reconstruction when coarse categories are answered.} Answered minus own reconstruction, mean over subjects 1, 2, 5, and 7 on 1,000 test images; in brackets, the 95\% confidence interval from a paired bootstrap over images. One answer: the coarse category that the model is least certain about; 12: all coarse categories. Fine mAP: fine-category mAP of the readout from the reconstruction. Detection F1: Faster R-CNN (Sec.~\ref{sec:supp_eval}). Bold: interval excludes zero.}
\centering\small\setlength{\tabcolsep}{0.6pt}
\begin{tabular}{llrrrrr}
\toprule
Decoder & Answers & CLIP-L & DINOv2 & Detection F1 & Fine mAP & VLM accuracy\\
\midrule
Parallel & 1 & $-$.0002 [$-$.0010, .0006] & .0004 [$-$.0012, .0019] & $-$.0023 [$-$.0069, .0020] & .0006 [$-$.0046, .0075] & $-$.0010 [$-$.0062, .0048]\\
Ours & 1 & \textbf{.0025} [.0014, .0035] & \textbf{.0054} [.0034, .0075] & \textbf{.0092} [.0039, .0147] & \textbf{.0105} [.0055, .0165] & .0022 [$-$.0045, .0085]\\
\midrule
Parallel & 12 & .0004 [$-$.0005, .0014] & \textbf{.0019} [.0002, .0039] & .0005 [$-$.0048, .0053] & .0027 [$-$.0023, .0091] & .0015 [$-$.0055, .0082]\\
Ours & 12 & \textbf{.0061} [.0047, .0074] & \textbf{.0163} [.0138, .0188] & \textbf{.0135} [.0078, .0195] & \textbf{.0300} [.0236, .0388] & \textbf{.0173} [.0095, .0253]\\
\bottomrule
\end{tabular}
\label{tab:supp_answers}
\end{table*}

\section{Contribution of Each Part of the Condition}
 \label{sec:supp_components} 
\begin{figure}[t]
\centering\includegraphics[width=\linewidth]{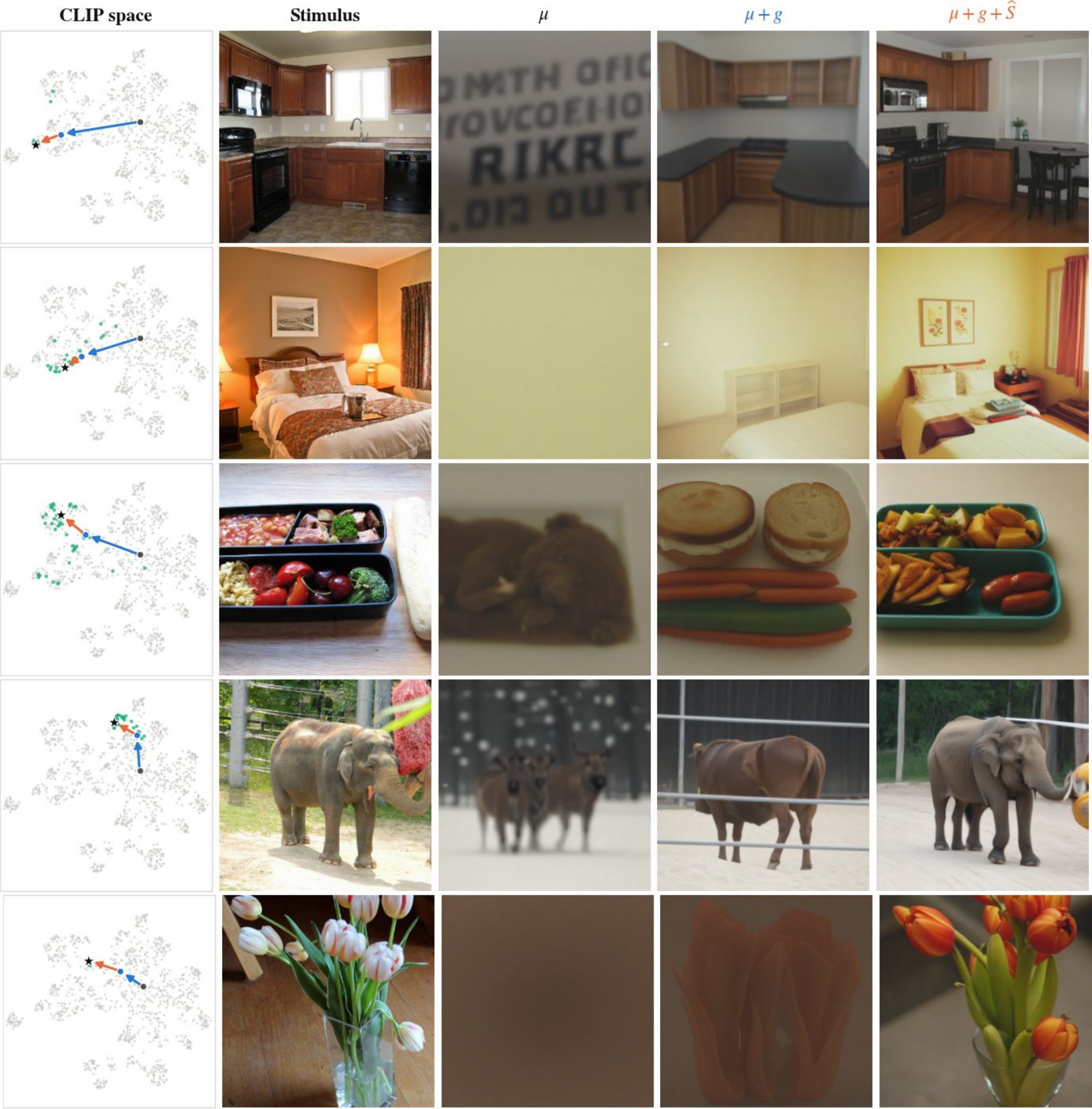}
\caption{\textbf{Building the condition.} Left: map of the 1,000 test stimuli (UMAP of their CLIP features; green: stimuli of the same category; star: the stimulus), with the condition moving from $\mu$ to $\mu+g$ (blue) and to $\mu+g+\widehat S$ (orange), drawn where the stimuli it retrieves lie. Right: the stimulus and the reconstructions from each condition.}
\label{fig:supp_components}
\end{figure}

 Eq.~\eqref{eq:combine} builds the condition from the reference $\mu$, the overall scene semantics $g$, and the token residual $\widehat S$. To show what each part adds, we reconstruct the 1,000 test images of subject 1 from $\mu$ alone, from $\mu+g$, and from the full condition $\mu+g+\widehat S$; the generator, the FS start from the low-level latent, and the refinement are those of MindPrism (Table~\ref{tab:supp_components}, Fig.~\ref{fig:supp_components}).

\paragraph{Condition.}
We compare each condition with the CLIP features of the 1,000 test stimuli (cosine over the flattened token arrays). Adding $g$ moves the condition into the category of the stimulus: among the ten closest stimuli, the fraction that shares the category of the stimulus rises from .06 to .55, close to the .57 of the stimulus itself. Adding $\widehat S$ then moves it within this category to the stimulus: the fraction stays the same (.54), while the stimulus becomes the closest of the 1,000 in 97.9\% of the cases instead of 33.7\%. This is the behavior sketched in Fig.~\ref{fig:architecture}b.

\paragraph{Reconstruction.}
The reconstructions follow the same two steps. Adding $g$ recovers the kind of scene (VLM accuracy 2.9\% to 48.5\%, CLIP-L .552 to .678), and adding $\widehat S$ recovers the objects of the stimulus (detection F1 .405 to .663, DINOv2 .294 to .484, VLM accuracy 76.5\%) and their arrangement (Fig.~\ref{fig:spatial}). In Fig.~\ref{fig:supp_components}, $\mu+g$ already draws a kitchen, a bedroom, a meal, and a cow; $\mu+g+\widehat S$ adds the stove and the window, the lamps and the pictures, and the lunch box of the stimulus, and corrects the predicted cow to an elephant. The tulips appear only with $\widehat S$.

\begin{table}[t]
\caption{\textbf{Contribution of each part of the condition} (subject 1, 1,000 test images). Only the condition differs. Same cat.: fraction of the ten test stimuli closest to the condition that share the category of the stimulus (.57 for the stimulus itself). Retr.: the stimulus is the closest of the 1,000 (\%). Det.\ F1: detection F1 as in Table~\ref{tab:supp_answers}. VLM: accuracy of the vision-language judge (\%).}
\centering\small\setlength{\tabcolsep}{2.6pt}
\begin{tabular}{lcccccc}
\toprule
& \multicolumn{2}{c}{Condition} & \multicolumn{4}{c}{Reconstruction}\\
\cmidrule(lr){2-3}\cmidrule(lr){4-7}
Condition & Same cat. & Retr. & CLIP-L & DINO & Det.\ F1 & VLM\\
\midrule
$\mu$ & .06 & 0.1 & .552 & .034 & .034 & 2.9\\
$\mu+g$ & .55 & 33.7 & .678 & .294 & .405 & 48.5\\
$\mu+g+\widehat S$ & .54 & 97.9 & .751 & .484 & .663 & 76.5\\
\bottomrule
\end{tabular}
\label{tab:supp_components}
\end{table}

\section{Token Residuals: Full Results}
\label{sec:supp_residuals} 
\begin{figure*}[t]
\centering\includegraphics[width=\textwidth]{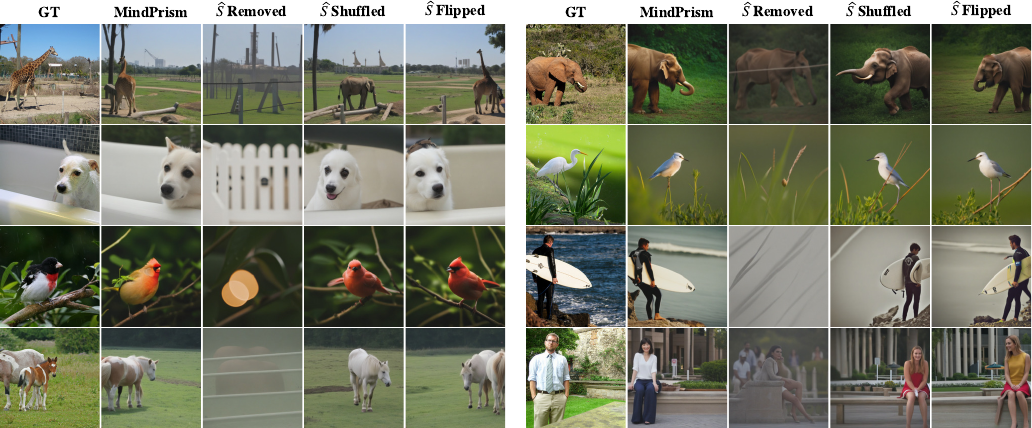}
\caption{\textbf{Token residual interventions: further examples.} As Fig.~\ref{fig:spatial}, left: only the predicted residual $\widehat S$ in the condition is removed, shuffled across token positions, or flipped left to right.}
\label{fig:supp_residual_qual}
\end{figure*}

Table~\ref{tab:supp_residuals} complements Fig.~\ref{fig:spatial} with the fraction of found objects and with all objects, not only those away from the image center. Removing $\widehat S$ roughly halves the fraction of found objects (.677 to .369 for all objects), whereas shuffling and flipping leave it nearly unchanged (.665 and .675) and only change where the objects are drawn; since these two keep the statistics of the residual to which the generator was adapted, they are the cleaner controls. For off-center objects, flipping makes the overlap with the mirrored box (.169) exceed that with the true box (.132), the opposite of the unmodified residual (.067 and .258). Fig.~\ref{fig:supp_residual_qual} shows further examples.

\begin{table}[t]
\caption{\textbf{Residual interventions, all numbers.} Found: an object of the category is detected; IoU with the true box and with the left--right mirrored box. All: 3,688 objects; off-center: 1,944.}
\centering\small\setlength{\tabcolsep}{3.2pt}
\begin{tabular}{lrrrrrr}
\toprule
& \multicolumn{3}{c}{All objects} & \multicolumn{3}{c}{Off-center objects}\\
\cmidrule(lr){2-4}\cmidrule(lr){5-7}
$\widehat S$ & Found & IoU & Mirror & Found & IoU & Mirror\\
\midrule
Unchanged & .677 & .327 & .194 & .628 & .258 & .067\\
Removed & .369 & .135 & .117 & .322 & .081 & .056\\
Shuffled & .665 & .260 & .203 & .617 & .182 & .097\\
Flipped & .675 & .232 & .267 & .627 & .132 & .169\\
\bottomrule
\end{tabular}
\label{tab:supp_residuals}
\end{table}

\paragraph{Other methods and further controls.}
Table~\ref{tab:supp_objects} extends the analysis to the other methods, and to a further control. A ground-truth object is recovered if an object of its category is detected in the reconstruction, and localized if the detected box center lies within .15 of the true center (normalized image coordinates). MindPrism recovers and localizes more objects than the compared methods. As a control, we replace $\widehat S$ with the residual of another test image, rescaled to the norm of the predicted one: only 17\% of the objects are then recovered and 3\% localized, so the effect of $\widehat S$ is specific to the stimulus and not a consequence of its strength.

\begin{table}[t]
\caption{\textbf{Object recovery and localization.} Fraction of the 7,376 ground-truth objects of subjects 1, 2, 5, and 7 that are recovered and localized. $^*$: differs from MindPrism (95\% bootstrap confidence interval over test images excludes zero and $p<.05$, Wilcoxon).}
\centering\small\setlength{\tabcolsep}{6pt}
\begin{tabular}{lcc}
\toprule
Reconstruction & Recovered & Localized\\
\midrule
MindPrism & .670 & .472\\
MindEye2 & .601$^*$ & .374$^*$\\
Brain-IT & .644$^*$ & .446$^*$\\
$\widehat S$ of another image & .172$^*$ & .034$^*$\\
\bottomrule
\end{tabular}
\label{tab:supp_objects}
\end{table}

\section{Frequency Split Initialization: Additional Results}
\label{sec:supp_fs}
\begin{figure*}[t]
\centering\includegraphics[width=\textwidth]{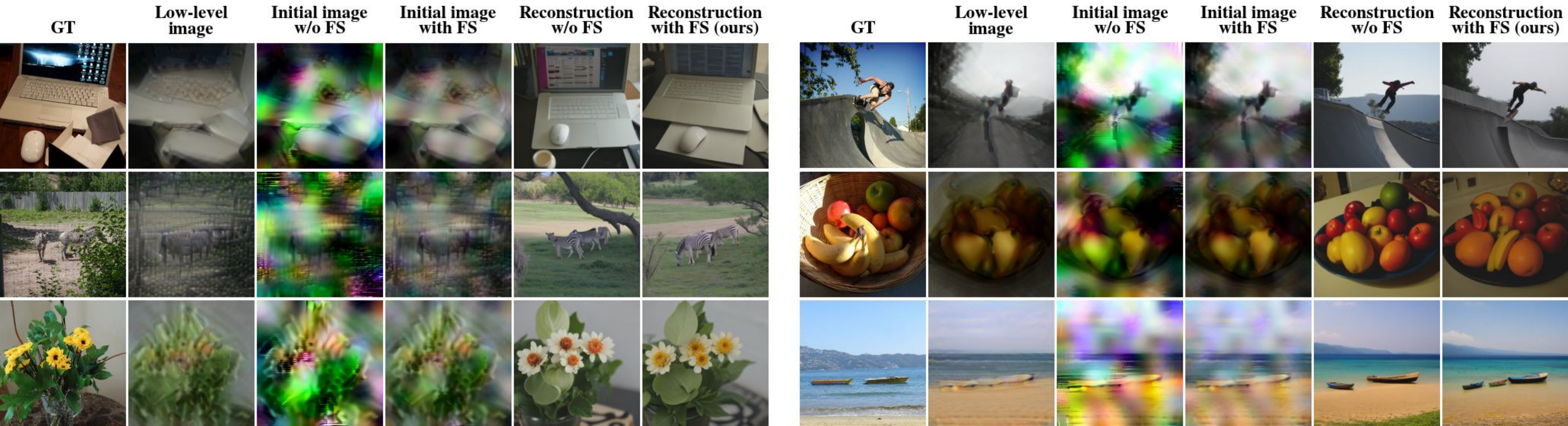}
\caption{\textbf{Frequency Split Initialization: further examples.} As Fig.~\ref{fig:fs}, left: only the starting noise differs; the initial images are shown in the coarse view.}
\label{fig:supp_fs_qual}
\end{figure*}

\paragraph{Further examples.}
Fig.~\ref{fig:supp_fs_qual} shows further examples of Fig.~\ref{fig:fs}: with the Gaussian start, the reconstructions drift away from the layout and colors of the low-level image, and with FS they keep them.

\paragraph{Per subject.}
Table~\ref{tab:supp_fs} reports, for every evaluated subject, the fraction of test images whose reconstruction is closer to the stimulus with FS than without it. The pattern of Fig.~\ref{fig:fs} holds in each subject: FS is closer in SSIM, PixCorr, and low-frequency color for 65--75\% of the images, and its initial image is closer to the low-level image for every test image.

\begin{table}[t]
\caption{\textbf{Fraction of test images that FS brings closer to the stimulus.} Per evaluated subject, 1,000 test images each. Start: the initial image is closer to the low-level image ($\Delta E$).}
\centering\small\setlength{\tabcolsep}{4.5pt}
\begin{tabular}{lrrrr}
\toprule
Subject & SSIM & PixCorr & Color ($\Delta E$) & Start\\
\midrule
1 & .745 & .691 & .695 & 1.000\\
2 & .731 & .710 & .695 & 1.000\\
5 & .739 & .659 & .687 & 1.000\\
7 & .727 & .646 & .652 & 1.000\\
\midrule
Mean & .736 & .677 & .682 & 1.000\\
\bottomrule
\end{tabular}
\label{tab:supp_fs}
\end{table}

\paragraph{Does FS lock in errors of the low-level image?}
We divide each image into $7\times7$ regions and compare the low-frequency color of each region with the stimulus. Of the regions where the low-level image is most accurate (lowest 30\% of its region errors), more stay accurate with FS than without it (67.1\% vs.\ 61.4\%); of those where it is least accurate (highest 30\%), as many are corrected as without FS (33.5\% vs.\ 33.8\%). FS thus preserves what the low-level image got right without preventing the generator from correcting inaccurately reconstructed regions.

\paragraph{Starting later or adding less noise.}
A later start step and a smaller noise scale are the standard ways to keep more of the input in image-guided diffusion. Table~\ref{tab:supp_later} compares them with FS on subject 1 under the same condition, generator, and noise seed. Both raise PixCorr and SSIM, but at the cost of the semantic metrics: the two settings whose PixCorr on the validation set is closest to that of FS (start step 24, and Gaussian noise scaled by 0.7) lower CLIP-L by .008 and DINOv2 by .011--.012 relative to FS. Conversely, the start step that keeps the CLIP-L of FS (step 16) reaches a PixCorr .020 lower, so FS improves the trade-off rather than moving along it. Reaching the PixCorr of FS with Gaussian noise in this way removes 51--77\% of the noise energy, compared with 6.5\% for FS.

\begin{table}[t]
\caption{\textbf{Later start and smaller noise scale} (subject 1, 1,000 test images). Only the start of denoising differs; step: start step of the 50-step sampler, $\times 0.7$: noise scaled by 0.7. Differences in the text are computed before rounding.}
\centering\small\setlength{\tabcolsep}{0.4pt}
\begin{tabular}{lcccccc}
\toprule
Start & PixCorr & SSIM & CLIP-L & DINO & Eff.$\downarrow$ & SwAV$\downarrow$\\
\midrule
Gaussian, step 14 & .428 & .502 & .755 & .486 & .528 & .294\\
Gaussian, step 16 & .434 & .506 & .751 & .480 & .528 & .294\\
Gaussian, step 18 & .439 & .511 & .749 & .477 & .530 & .294\\
Gaussian, step 20 & .445 & .516 & .748 & .479 & .532 & .294\\
Gaussian, step 24 & .457 & .527 & .744 & .473 & .536 & .298\\
Gaussian $\times 0.7$, step 14 & .458 & .533 & .744 & .472 & .545 & .308\\
\midrule
FS, step 14 (ours) & .453 & .510 & .751 & .484 & .527 & .292\\
\bottomrule
\end{tabular}
\label{tab:supp_later}
\end{table}

\paragraph{Width of the removed band.}
Table~\ref{tab:supp_tau} varies the standard deviation $\tau$ of the low-pass filter on subject 1; a smaller $\tau$ removes a wider band. Removing only the mean of the noise has no effect, so the gain comes from spatial low frequencies. PixCorr and SSIM increase steadily as more of the band is removed, while CLIP-L stays within .006 of the Gaussian start down to $\tau=1$ and collapses only at $\tau=0.5$, where 82\% of the noise variance is removed. The effect is thus not confined to one filter width. On the validation set, every other width loses to $\tau=2$ on at least one of the eight standard metrics, and we keep this value.

\begin{table}[t]
\caption{\textbf{Width of the removed low-frequency band.} Removed: share of the noise variance removed (\%).}
\centering\small\setlength{\tabcolsep}{2.3pt}
\begin{tabular}{lccccc}
\toprule
Starting noise & Removed & PixCorr & SSIM & CLIP-L & DINO\\
\midrule
Gaussian (no FS) & 0 & .428 & .502 & .755 & .486\\
Mean removed only & 0 & .429 & .502 & .755 & .487\\
$\tau=8$ & 1 & .434 & .503 & .754 & .487\\
$\tau=4$ & 2 & .442 & .505 & .752 & .484\\
$\tau=3$ & 3 & .446 & .506 & .753 & .484\\
$\tau=2$ (ours) & 6 & .453 & .510 & .751 & .484\\
$\tau=1.5$ & 11 & .459 & .514 & .750 & .483\\
$\tau=1$ & 24 & .467 & .524 & .749 & .481\\
$\tau=0.5$ & 82 & .477 & .553 & .701 & .394\\
\bottomrule
\end{tabular}
\label{tab:supp_tau}
\end{table}

\begin{table*}[t]
\caption{\textbf{Frequency Split Initialization applied to Brain-IT.} Mean over subjects 1, 2, 5, and 7 on 1,000 test images. Both Brain-IT rows are rendered by us with the Brain-IT pipeline and the same noise seed and differ only in the starting noise, so the first row differs slightly from Table~\ref{tab:main}. Differences in the text are computed before rounding.}
\centering\small\setlength{\tabcolsep}{6pt}
\begin{tabular}{lrrrrrrrrrr}
\toprule
Method & PixCorr$\uparrow$ & SSIM$\uparrow$ & Alex(2)$\uparrow$ & Alex(5)$\uparrow$ & Inc.$\uparrow$ & CLIP$\uparrow$ & Eff.$\downarrow$ & SwAV$\downarrow$ & CLIP-L$\uparrow$ & DINO$\uparrow$\\
\midrule
Brain-IT & .380 & .496 & .987 & .995 & .974 & .962 & .566 & .321 & .734 & .447\\
Brain-IT + FS & .406 & .505 & .987 & .995 & .973 & .963 & .562 & .318 & .734 & .450\\
\midrule
MindPrism (with FS) & .400 & .501 & .990 & .996 & .979 & .970 & .543 & .303 & .743 & .465\\
\bottomrule
\end{tabular}
\label{tab:supp_bitfs}
\end{table*}

\begin{figure*}[t]
\centering\includegraphics[width=\textwidth]{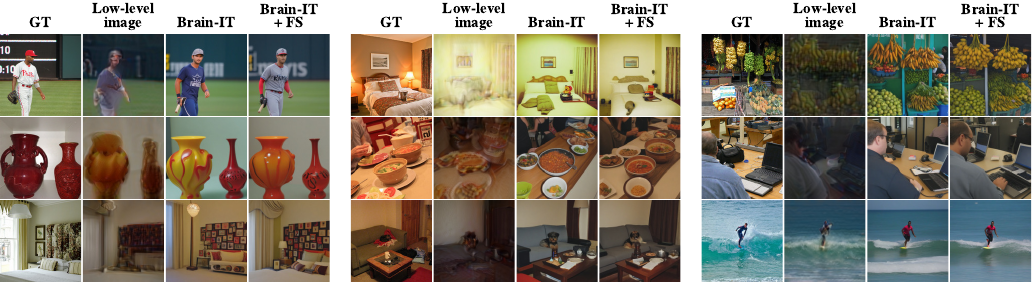}
\caption{\textbf{Frequency Split Initialization in another pipeline.} Brain-IT with its Gaussian start and with our FS start; condition, generator, low-level image, and refinement are those of Brain-IT, without retraining.}
\label{fig:supp_bitfs_qual}
\end{figure*}

\paragraph{FS in another pipeline.}
FS changes only the starting noise and needs no training, so it applies to any pipeline that starts from a decoded low-level image. Table~\ref{tab:supp_bitfs} applies it to Brain-IT without retraining, keeping its own condition, generator, low-level image, and refinement. FS raises PixCorr by .027 and SSIM by .009, about as much as in MindPrism, and also improves EfficientNet and SwAV significantly; no metric becomes worse in any of the four subjects, and CLIP-L is unchanged ($+.0007$, 95\% CI [$-$.0010, .0023]). FS thus improves the low-level fidelity of another pipeline as well (Fig.~\ref{fig:supp_bitfs_qual}).

\begin{table}[t]
\caption{\textbf{How closely reconstructions follow the low-level image.} Pixel correlation and SSIM between each final reconstruction and its low-level image (not the stimulus); mean over subjects 1, 2, 5, and 7 on 1,000 test images. The last two columns repeat PixCorr and SSIM with the stimulus.}
\centering\small\setlength{\tabcolsep}{2.0pt}
\begin{tabular}{lrrrr}
\toprule
& \multicolumn{2}{c}{To low-level} & \multicolumn{2}{c}{To stimulus}\\
\cmidrule(lr){2-3}\cmidrule(lr){4-5}
Reconstruction & Pix. & SSIM & PixCorr & SSIM\\
\midrule
Low-level image & 1 & 1 & .435 & .519\\
\midrule
Brain-IT & .654 & .505 & .377 & .496\\
Brain-IT + FS & .707 & .525 & .406 & .505\\
MindPrism, Gaussian start & .621 & .486 & .375 & .493\\
MindPrism & .668 & .503 & .400 & .501\\
MindPrism w/o Spatial Estimator & .668 & .513 & .388 & .505\\
\bottomrule
\end{tabular}
\label{tab:supp_lowlevel}
\end{table}

\paragraph{PixCorr, SSIM, and the low-level image.}
With FS applied to both pipelines, Brain-IT is slightly higher in PixCorr and SSIM (.406 and .505 vs.\ .400 and .501), and MindPrism is significantly higher on the other six standard metrics, in CLIP-L (.743 vs.\ .734), and in DINOv2 (.465 vs.\ .450). PixCorr and SSIM largely reward closeness to the low-level image, which itself reaches .435 and .519, more than any final reconstruction. With either start, the reconstructions of Brain-IT stay closer to the low-level image than ours (Table~\ref{tab:supp_lowlevel}; the 95\% confidence intervals of the differences exclude zero), consistent with its weak token residual. MindPrism departs further from the low-level image and still reaches nearly the same PixCorr, so a larger part of its pixel agreement with the stimulus comes from the condition: the change it makes to the low-level image agrees better with what this image misses (pixel correlation between reconstruction minus low-level image and stimulus minus low-level image .213 vs.\ .204 for Brain-IT + FS, 95\% CI of the difference $[.004, .013]$). The Spatial Estimator shows this directly: it raises PixCorr with the stimulus from .388 to .400 while the correlation with the low-level image is unchanged (.668).

\paragraph{Category content and object placement with FS in both pipelines.}
Brain-IT + FS and MindPrism start from the same low-level image with the same FS noise and differ in the condition and in the generator adapted to it (Table~\ref{tab:supp_bitfs_obj}). In Brain-IT, FS leaves the category content unchanged and raises the fraction of objects drawn at their true position ($+.014$, $[.004, .024]$). MindPrism remains significantly higher than Brain-IT + FS in fine-category mAP, detection recall and mAP, and the fractions of recovered and localized objects. In MindPrism itself, FS does not change the fraction of localized objects (.469 with the Gaussian start and .472 with FS), which is already above what Brain-IT reaches with FS (.460). Where objects are drawn is thus set by the condition of MindPrism, and FS adds the low-frequency layout and color of the low-level image, which PixCorr and SSIM measure; in Brain-IT, whose condition varies little across positions, part of the placement comes from the start, which FS preserves.

\begin{table}[t]
\caption{\textbf{Category content and object placement with FS in both pipelines.} Readouts from the reconstruction and Mask2Former detection as in Table~\ref{tab:semantic}, here on all 1,000 test images (the detection columns of Table~\ref{tab:semantic} use the 982 images available for every method, hence small differences in the third decimal); recovered and localized objects as in Table~\ref{tab:supp_objects}. Mean over subjects 1, 2, 5, and 7. $^*$: MindPrism differs from the row (95\% bootstrap confidence interval over test images excludes zero).}
\centering\small\setlength{\tabcolsep}{2.6pt}
\begin{tabular}{lcccccc}
\toprule
& \multicolumn{2}{c}{Fine category} & \multicolumn{2}{c}{Detection} & \multicolumn{2}{c}{Objects}\\
\cmidrule(lr){2-3}\cmidrule(lr){4-5}\cmidrule(lr){6-7}
Reconstruction & mAP & top-1 & Recall & mAP & Recov. & Local.\\
\midrule
Brain-IT & .551$^*$ & .655$^*$ & .653$^*$ & .424$^*$ & .644$^*$ & .446$^*$\\
Brain-IT + FS & .546$^*$ & .660 & .654$^*$ & .425$^*$ & .651$^*$ & .460$^*$\\
MindPrism & .586 & .669 & .675 & .464 & .670 & .472\\
\bottomrule
\end{tabular}
\label{tab:supp_bitfs_obj}
\end{table}

\paragraph{Is the gain of FS a blur effect?}
PixCorr and SSIM favor smooth images, so we measured sharpness as the mean gradient magnitude of the gray image. FS lowers it by 6\% (MindPrism .0214 to .0201; stimuli .0403, low-level images .0134), a small part of the distance to the low-level image, and with FS in both pipelines the reconstructions of MindPrism are slightly sharper than those of Brain-IT. As a control, we blurred the Gaussian-start reconstructions of MindPrism until they were slightly smoother than those with FS. At the $224\times224$ resolution of this control, blurring raises their PixCorr by .002, against .024 for FS (difference .022, 95\% CI $[.019, .025]$), i.e., approximately one-tenth of the gain, and their SSIM by .004, against .007 for FS. The PixCorr gain of FS is therefore not a consequence of smoother images.

\paragraph{Where FS helps.}
We split the 4,000 pairs of subject and test image into thirds by the pixel correlation of the low-level image with the stimulus (.14, .44, and .70 on average). In PixCorr, the reconstruction with FS is closer to the stimulus than the one with the Gaussian start for 58\%, 72\%, and 73\% of the pairs, with mean gains of .016, .034, and .024. FS thus helps more often when the low-level image is accurate, and its mean effect remains positive when it is not, in line with the region-level analysis above.

\section{Additional Qualitative Results}
\label{sec:supp_qual} 
\begin{figure*}[t]
\centering\includegraphics[width=\textwidth]{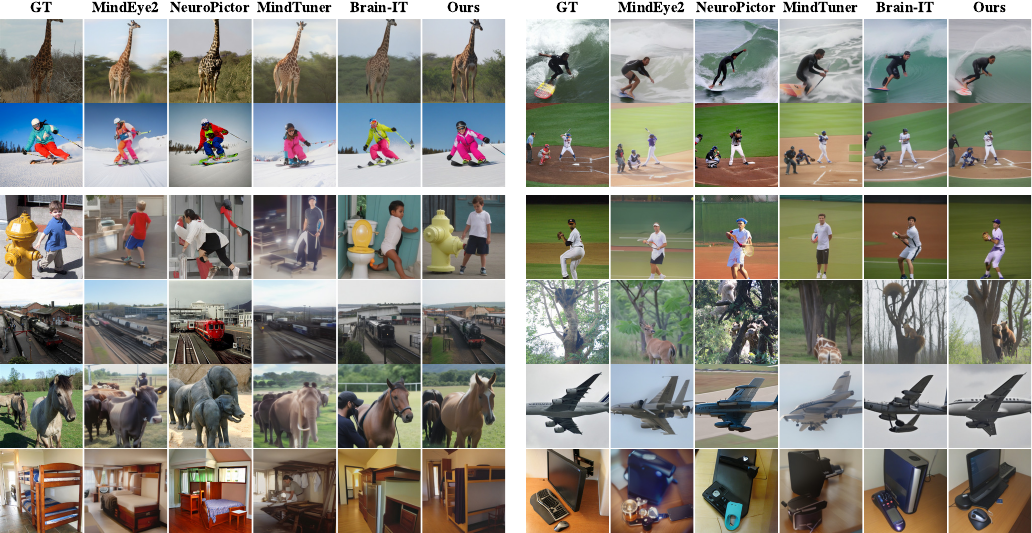}
\caption{\textbf{Qualitative reconstruction results for subject 1.}}
\label{fig:supp_qual_s1}
\end{figure*}

\begin{figure*}[t]
\centering\includegraphics[width=\textwidth]{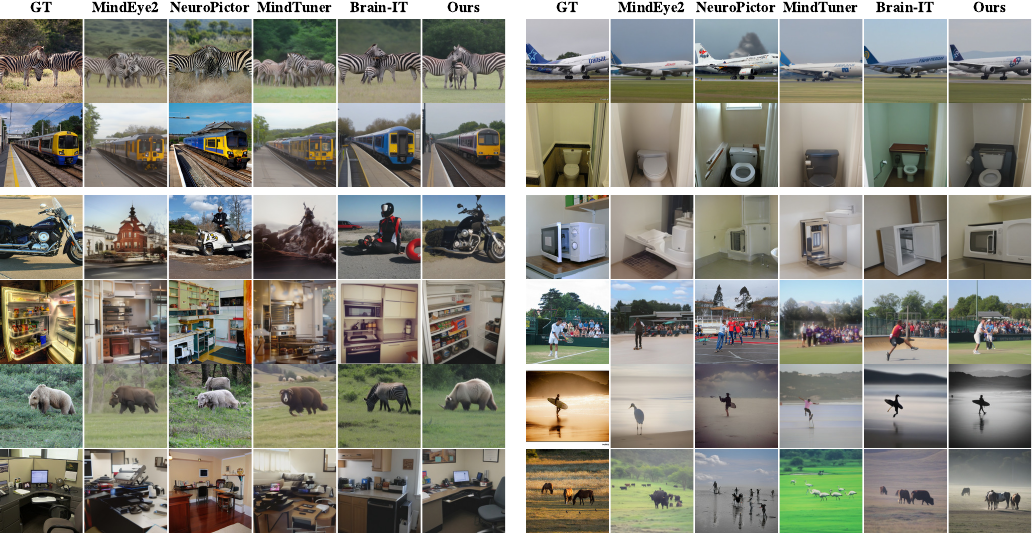}
\caption{\textbf{Qualitative reconstruction results for subject 2.}}
\label{fig:supp_qual_s2}
\end{figure*}

\begin{figure*}[t]
\centering\includegraphics[width=\textwidth]{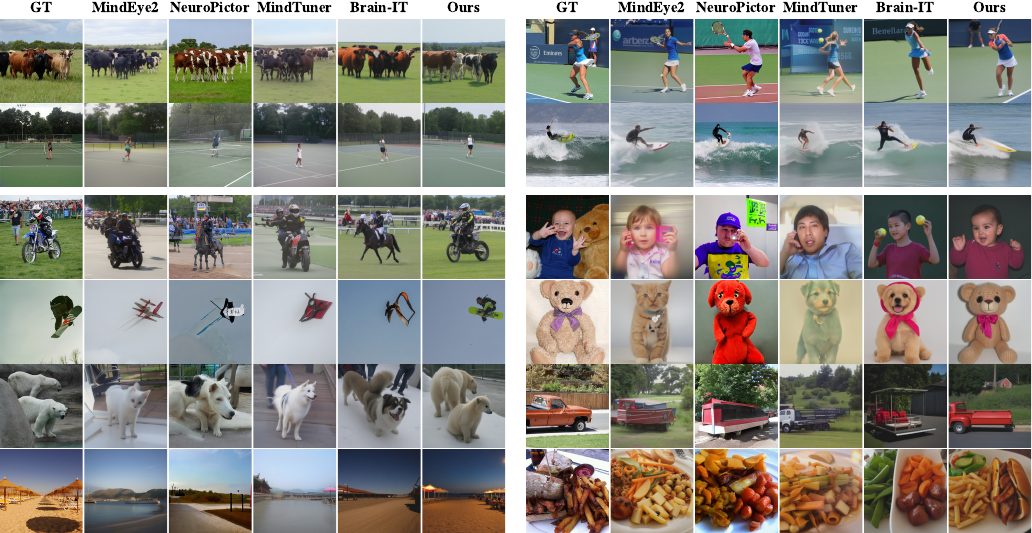}
\caption{\textbf{Qualitative reconstruction results for subject 5.}}
\label{fig:supp_qual_s5}
\end{figure*}

\begin{figure*}[t]
\centering\includegraphics[width=\textwidth]{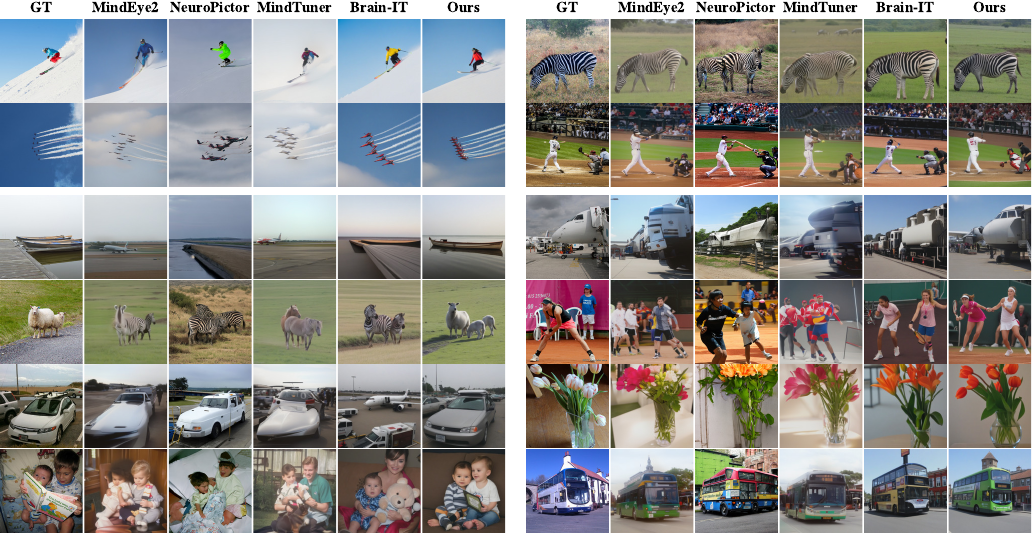}
\caption{\textbf{Qualitative reconstruction results for subject 7.}}
\label{fig:supp_qual_s7}
\end{figure*}

\begin{figure*}[t]
\centering\includegraphics[width=\textwidth]{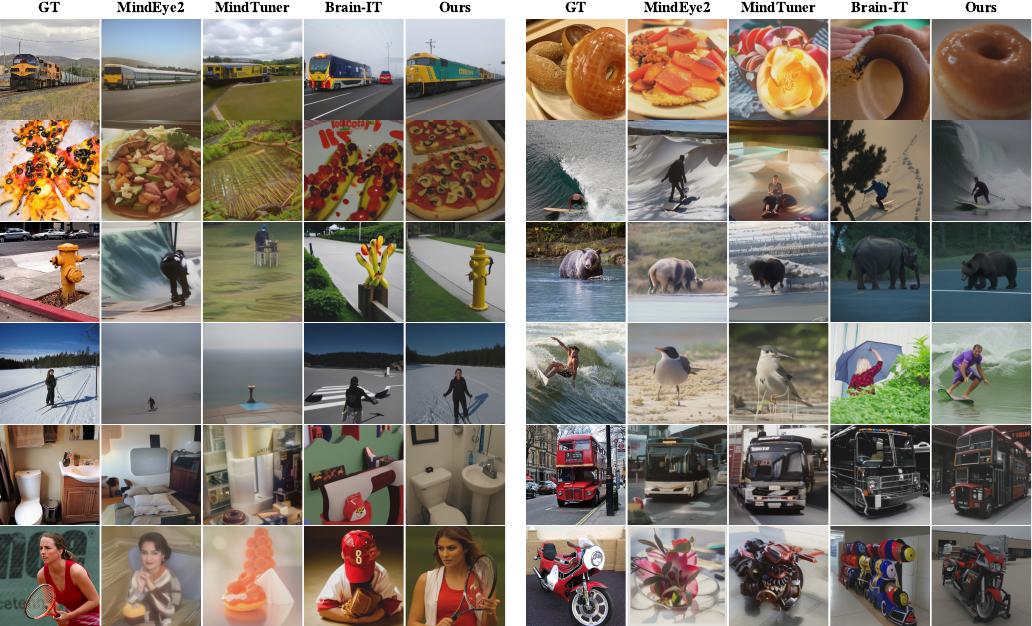}
\caption{\textbf{Qualitative comparison with one hour of data.} Stimuli (GT) and reconstructions from MindEye2, MindTuner, Brain-IT, and MindPrism (Ours) in the one-hour setting of Table~\ref{tab:main}.}
\label{fig:supp_qual_1h}
\end{figure*}

\begin{figure*}[t]
\centering\includegraphics[width=\textwidth]{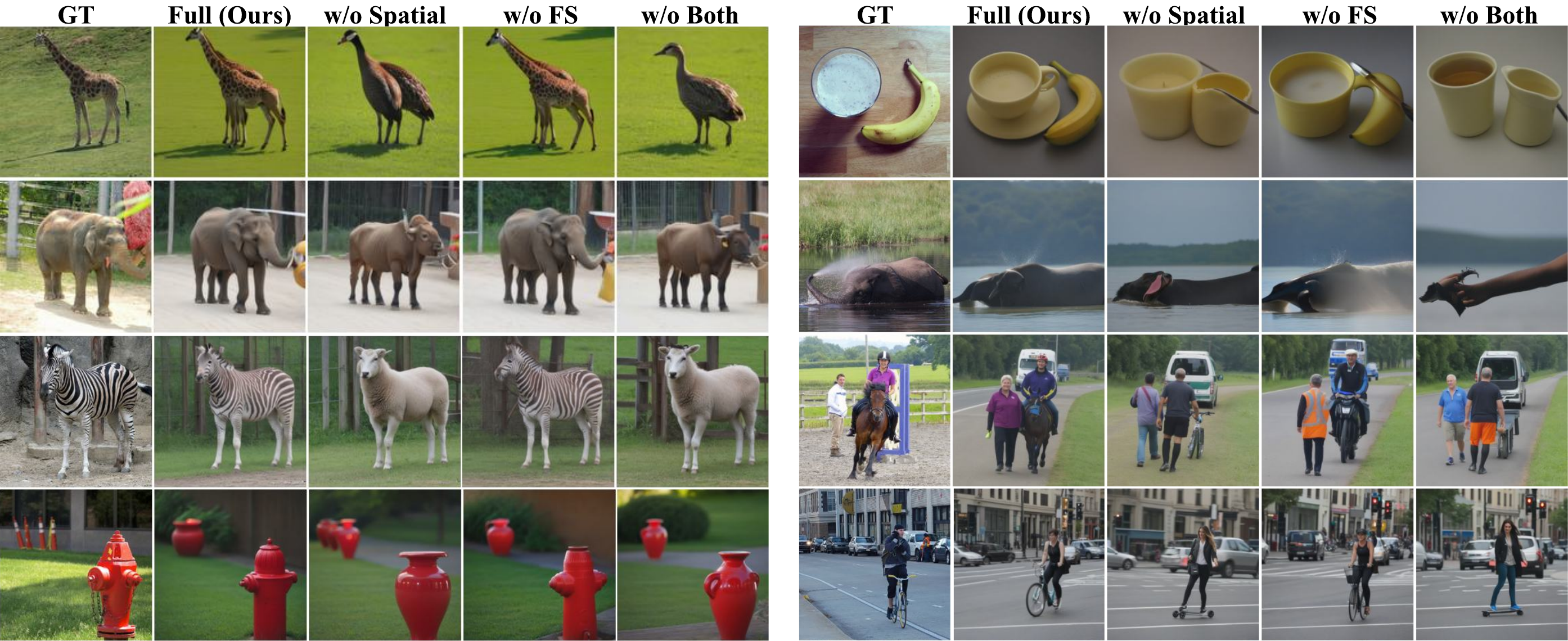}
\caption{\textbf{Qualitative component ablation.} Reconstructions of the full model and of the variants of Table~\ref{tab:ablation} without the Spatial Estimator, without Frequency Split Initialization (FS), or without both.}
\label{fig:supp_abl_qual}
\end{figure*}

Figs.~\ref{fig:supp_qual_s1}--\ref{fig:supp_qual_s7} compare the reconstructions of all methods for each of the four evaluated subjects. Fig.~\ref{fig:supp_qual_1h} shows reconstructions with one hour of data per evaluated subject (Table~\ref{tab:main}, bottom), and Fig.~\ref{fig:supp_abl_qual} shows the component ablation of Table~\ref{tab:ablation}: without the Spatial Estimator, objects of the stimulus are more often replaced by another category or lost, and without FS, the reconstructions follow the layout and colors of the low-level image less closely.

